\documentclass[11pt,a4paper]{article}
\usepackage[utf8]{inputenc}
\usepackage{amsthm,amsmath,amssymb,amsfonts,amsthm}
\usepackage{bm}
\usepackage{dsfont}
\usepackage{mathtools}
\usepackage{booktabs}
\usepackage{graphicx}
\usepackage{float}
\usepackage{nicefrac}
\usepackage{hyperref} % Optional: for clickable links
\usepackage{cleveref} % MUST BE LOADED LAST
\usepackage{enumitem}

\newtheorem{assumption}{Assumption}
\newtheorem{lemma}{Lemma}

\newtheorem{claim}{Claim}
\newtheorem{theorem}{Theorem}
\newtheorem{corollary}{Corollary}
\crefname{assumption}{assumption}{assumptions}

\newcommand{\ex}[1]{\mathbb{E} \left[ #1 \right]}

\newcommand{\norm}[1]{\left\lVert #1 \right\rVert}
\newcommand{\abs}[1]{\left\lvert #1 \right\rvert}
\newcommand{\inner}[1]{\left\langle #1 \right\rangle}
\newcommand{\lossg}[1]{\nabla_{\theta} \ell \left(#1 \right)}
\newcommand{\loss}[1]{\ell \left(#1 \right)}

\newcommand{\lossexp}[1]{\mathbb{L} \left( #1 \right)}
\newcommand{\hessianp}{\nabla^p \mathbb{L} \left( \degsad \right)}
\newcommand{\hessiank}[1]{\nabla^{#1} \mathbb{L} \left( \degsad \right)}
\newcommand{\Losssampleg}{\nabla_{\theta} \mathcal{L}}
\newcommand{\minibatch}{\mathcal{M}}
\newcommand{\set}[1]{\left\{ #1 \right\}}
\newcommand{\tha}[1]{#1$^{\text{th}}$}
\newcommand{\emin}{\vec{e}_{min}}
\newcommand{\mumin}{\mu_{min}}
\newcommand{\mudeg}{\mu_{deg}}
\newcommand{\localmin}{\theta_{min}}

\newcommand{\an}{\alpha_n}
\newcommand{\vcomp}[1]{\vec{v}_{\complement, #1}}

\newcommand{\uu}{\vec{u}}
\newcommand{\saddle}{\theta_{sdl}}
\newcommand{\degsad}{\theta_{deg}}
\newcommand{\squar}[1]{\left( #1\right)^2}
\newcommand{\cexp}[2]{\mathbb{E} \left[#1 \mid \mathcal{F}_{#2} \right]}
\newcommand{\lossgexp}{\nabla_\theta \mathbb{L}}
\newcommand{\hessian}[1]{\nabla_\theta ^2\mathbb{L} \left( #1 \right)}
\newcommand{\expd}[2]{\mathbb{E}_{#1} \left[ #2\right]}
\newcommand{\filter}{\mathcal{F}}
\newcommand{\stopz}[1]{Z_{#1 \wedge \tau}}
\newcommand{\stopx}[1]{X_{#1 \wedge \tau}}

\usepackage{glossaries}
\makeglossaries

\newacronym{kl}{K--\L}{Kurdyka--\L{}ojasiewicz}
\newacronym{lklr}{LK\L R}{local Kurdyka--\L{}ojasiewicz region}
\newacronym{pl}{P--\L}{Polyak--\L{}ojasiewicz}
\newacronym{lplr}{LP\L R}{local Polyak--\L{}ojasiewicz region}
\newacronym{rl}{RL}{Reinforcement Learning}
\newacronym{fim}{FIM}{Fischer Information Matrix}
\newacronym{dnn}{DNN}{Deep Neural Network}
\newacronym{sgd}{SGD}{Stochastic Gradient Descent}
\newacronym{sa}{SA}{Stochastic Approximation Algorithms}
\newacronym{ntk}{NTK}{Neural Tangent Kernel}

\begin{document}

\title{Polynomial-Time Handovers from Strict and Degenerate Saddles to Local Polyak--\L{}ojasiewicz Basins in Deep Learning}

\author{ \textbf{Arunselvan Ramaswamy}  \texttt{arunselvan@iitb.ac.in} \\
        Department of Industrial Engineering and Operations Research\\
       Indian Institute of Technology Bombay\\
       Powai 400076, India
       \\
       \textbf{Parav Solanki} \texttt{24b4515@iitb.ac.in} \\
       Department of Industrial Engineering and Operations Research\\
       Indian Institute of Technology Bombay\\
       Powai 400076, India}

\maketitle

\begin{abstract}
Training deep neural networks requires navigating complex non-convex loss landscapes shaped by the geometry of the mountain pass theorem. While extensive literature addresses escaping strict saddle points via first- and second-order methods, Anandkumar and Ge established that deterministic lower-order information is fundamentally insufficient to escape higher-order degenerate saddles. Furthermore, existing escape guarantees rarely address the risk of sliding back into unstable saddle regions post-escape. In this paper, we provide an end-to-end theoretical analysis of stochastic gradient descent driven by Fischer Information Matrix--scaled anisotropic additive noise. We prove expected polynomial-time escape from both strict and degenerate saddle points. We formalize a structural \textit{handoff radius} $r$, establishing that the exit boundary of a saddle neighborhood directly overlaps with a local Polyak--\L{}ojasiewicz  or local Kurdyka--\L{}ojasiewicz region. Specifically, we demonstrate how the degree of saddle degeneracy $p$ explicitly governs the handoff radius and dictates the subsequent sub-linear or linear convergence rates. Leveraging Freidlin--Wentzell large deviation theory (via Azizian et al.) and Borkar's stochastic approximation lock-in framework, we prove that post-handover iterates remain locked inside the local minimum basin with high probability, avoiding slidebacks.
\end{abstract}

\section{Introduction} \label{sec:intro}
{T}{raining} \glspl{dnn} inherently requires navigating high-dimensional, non-convex loss landscapes shaped by the geometry of the mountain pass theorem \cite{ambrosetti1973dual}, \cite{dauphin2014identifying}, \cite{pennington2017geometry}. These surfaces are characterized by extensive saddle/flat regions (passes) interconnected with local minima (valleys). Theoretical and empirical analyses indicate that local minima concentrate within a narrow band near the global minimum \cite{choromanska2015loss}, establishing the broad consensus that finding any local minimum is sufficient in practice. Consequently, the central algorithmic challenge reduces to efficiently escaping strict and degenerate saddle points to reach a local minimum basin.

To address this challenge, \cite{ge2015escaping, jin2017escape} investigated polynomial-time guarantees for escaping strict saddle points in non-convex optimization. A core mechanism in these foundational works is the injection of isotropic noise. Specifically, Jin et al. \cite{jin2017escape} introduced Perturbed Gradient Descent (PGD), which injects uniform noise from a localized sphere whenever the iterate approaches a region with vanishing gradients. This perturbation leverages negative Hessian curvature ($\lambda_{\min}(\nabla^2 \mathbb{L}) < 0$) to drive the process out of the sticky neighborhood in polynomial time. However, such escape guarantees primarily focus on exiting the immediate vicinity of the saddle point, leaving open whether the iterate risks sliding back into the undesirable region post-escape. Borkar \cite{borkar2003avoidance} resolved this trajectory stability question using the theory of \gls{sa}, establishing precise conditions under which non-slideback into unstable stationary sets occurs with high probability.

While the majority of existing literature focuses exclusively on non-degenerate strict saddle points, higher-order degenerate saddles present a far more formidable theoretical bottleneck. Anandkumar and Ge \cite{anandkumar2016efficient} tackled degenerate saddle points using higher-order tensor decomposition, proving that deterministic first- and second-order information ($\lossgexp$ and $\nabla_\theta^2 \mathbb{L}$) is fundamentally insufficient for escape. Beyond \cite{anandkumar2016efficient}, rigorous theoretical treatments of degenerate saddle points remain sparse. Empirically, sample noise from stochastic updates often appears sufficient to nudge iterates away from flat regions, though not in a provably robust or systematic manner. Sankar et al. \cite{sankar2017saddles} empirically investigated whether optimization algorithms truly encounter or stall at higher-order saddle points in deep learning; while their study provided valuable qualitative observations on loss surface geometry, it left open formal analytical bounds and precise escape rates. More recently, Vlaski et al. \cite{vlaski2021second} showed that explicit noise injection is not always necessary for strict saddles, identifying sufficient conditions under which inherent mini-batch sampling variance alone accomplishes the escape.

Recently, Aich et al. \cite{PL} investigated the training dynamics of \glspl{dnn} within a \gls{lplr} and the broader \gls{kl} framework. By leveraging over-parameterization and wide-layer scaling at initialization, they ensure that the parameters originate directly inside an \gls{lplr}. Specifically, under the \gls{ntk} regime \cite{jacot2018neural} where layer width approaches infinity, demonstrate that initial parameter configurations satisfy the \gls{pl} condition. However, their theoretical setup leaves a formal gap regarding the dynamic handover from a (degenerate) saddle region to an \gls{lplr}, while also leaving unaddressed the issue of potential trajectory slide-back into unstable saddle neighborhoods. Aich et al. focus on these regions because they govern optimal optimization dynamics: convergence within a \gls{pl} basin is linear--the fastest possible rate--whereas inside a \gls{kl} basin, convergence is sub-linear. These rate regimes and their underlying dynamics have been extensively analyzed by Karandikar and Vidyasagar \cite{karandikar2024convergence} under highly general noise and geometric conditions.

Works such as Jin et al. \cite{jin2017escape} and Azizian et al. \cite{azizian2025global} establish tight escape complexity bounds for non-degenerate strict saddles ($p=2$) under first-order and momentum-based updates, they do not address higher-order degenerate saddles ($p \ge 3$) where lower-order derivatives vanish. In particular, Azizian et al. \cite{azizian2025global} use large deviations theory (LDT) to model stochastic gradient descent as a randomly perturbed dynamical system, deriving sharp transition times and characterizing long-run stationary distributions across metastates via Freidlin--Wentzell action functionals. However, their LDT analysis focuses on global escape times and mixing behavior across the energy landscape under standard mini-batch noise, rather than structural saddle escape driven by anisotropic noise. Furthermore, these existing frameworks concentrate primarily on exiting the immediate vicinity of a (strict) saddle point, without providing formal guarantees regarding trajectory retention or preventing slide-backs once the iterate transitions into a \gls{lplr}.

Despite these advancements, prior literature treats (strict) saddle point escape and subsequent basin convergence as isolated phenomena, leaving a theoretical gap between exit and convergence. In this work, we bridge this divide by analyzing a unified optimization framework driven by \gls{fim}-scaled noise. Our main contributions are:

\begin{enumerate}
    \item \textbf{Unified Polynomial-Time Escape:} We prove that \gls{fim}-scaled anisotropic noise acts as a directional amplifier along unstable manifolds, guaranteeing expected \\ polynomial-time escape from both strict saddles ($p=2$) and $p^{\text{th}}$-order degenerate saddles ($p \ge 3$).
    \item \textbf{The Handoff Boundary:} We formalize the \textit{handoff radius} $r$, demonstrating that the exit boundary of the saddle neighborhood directly overlaps with a domain satisfying either the \gls{lplr} or the \gls{lklr} condition.
    \item \textbf{Permanent Basin Retention:} Utilizing Freidlin--Wentzell large deviation theory (as developed in \cite{azizian2025global}) and Borkar's stochastic approximation lock-in framework, we prove that post-handover iterates remain locked inside the local minimum basin with high probability, preventing slide-backs and exhibiting convergence rates governed by the degree of saddle degeneracy.
    \item \textbf{Initialization-Agnostic Entry:} Unlike existing overparameterization frameworks that rely on wide-layer limits ($m \to \infty$) or specialized initializations to begin directly inside a PL region (e.g., \cite{PL}), our framework guarantees dynamic transition into an \gls{lplr} from arbitrary initializations in general finite-width non-convex landscapes.
\end{enumerate}

\section{Problem Setup}
We consider the following noise modulated version of \gls{sgd} in order to train feedforward \glspl{dnn}
\begin{equation}
    \theta_{n+1} = \theta_n - \alpha_n \left[ \Losssampleg_n + \Upsilon_n \right], \text{ where}
    \label{eq:graddescentstep}
\end{equation}

\begin{enumerate}
    \item $\Losssampleg_n = \frac{1}{M} \sum \limits_{m=1}^M \lossg{\theta_n, \xi_m},$ $M$ is the mini-batch size, $\minibatch_n = \set{\xi_m}_{1 \le m \le M}$ is the mini-batch of data used in the \tha{n} gradient descent step. $\ell(\theta, \xi)$ is the loss value when the \gls{dnn} weight vector is $\theta$ and the sample datapoint is $\xi.$
    \item $\set{\alpha_n}_{n \ge 0}$ is the given step-size sequence, also known as the learning rate.
    \item $\set{\Upsilon_n}_{n \ge 0}$ is the independent anisotropic noise sequence. The components of $\Upsilon_n$ are independent, the \tha{i} component $\Upsilon_n^i$ is $\pm \frac{\rho_1}{\rho_2 + \squar{\frac{\partial \mathcal{L}_n}{\partial \theta^i}}} $ with probability $1/2 .$ The positive constants $\rho_1$ and $\rho_2$ are dependent on the loss landscape and are fixed similarly to other hyperparameters such as the learning rate.
\end{enumerate}

We use $\ell$ when we refer to sample loss and $\mathbb{L}$ for expected loss. Then \\ $\mathbb{L}(\theta) \triangleq$ $\mathbb{E}_{\xi \sim \mathcal{P}(\mathcal{D})} \left[\ell(\theta, \xi)\right],$ where $\mathcal{P}(\mathcal{D})$ is the problem dependent data distribution. The following analysis covers the popular loss functions such as cross entropy (classification problems), mean-squared error (regression problems), and squared Bellman loss (reinforcement learning). We adopt only mild regularity conditions on the neural network architecture and loss function, all of which are standard throughout deep learning theory. First, we rewrite \cref{eq:graddescentstep} as follows:
\begin{equation}
    \label{eq:graddescentstep1}
    \theta_{n+1} = \theta_n - \alpha_n \left[\lossgexp_n  + \Upsilon_n + M_{n+1}\right],
\end{equation}
where $M_{n+1} = \Losssampleg_n - \lossgexp_n$ and $\lossgexp_n = \nabla_\theta \expd{\xi \sim \mathcal{P} \left(\mathcal{D} \right)}{\loss{\theta_n, \xi}}.$ The $M$ process tracks errors due to the use of sample gradients instead of expected ones. Moving forward, we will assume that the gradient and expectation are interchangeable.

\begin{assumption}
    \label{A:activation} The \gls{dnn} is composed of $\mathbb{C}^\infty$ activation functions.
\end{assumption}
Many widely used activations are $\mathbb{C}^\infty,$ e.g., Sigmoid, Tanh, Gaussian Error Linear Unit (GeLU), Truncated Gaussian Error Linear Unit (tGeLU) \cite{ramaswamy2023framework}. When using Sigmoid and Tanh activations, training suffers from the problem of vanishing gradients. This is because they have a very small operating window (compact range). Although a compact operating window facilitates stable training, it could also lead to exponentially slow training. These issues are remedied through the use of tGeLU where the operating window is chosen based on the problem at hand - yielding stable fast training.

\begin{assumption}
    \label{A:Lipschitz} 
%\newline \noindent
    \begin{enumerate}[label=\alph*)]
    \item $\nabla_\theta \mathbb{L}$ is locally Lipschitz continuous.
    \item $\nabla_\theta \ell(\theta, \xi)$ is also locally Lipschitz continuous in the $\theta$ coordinate such that the constants only depend on $\theta$ and not on $\xi.$
    \item Finally, $\nabla_\theta \mathbb{L} (\theta) =  \mathbb{E} \left[ \ell(\theta, \xi) \right] = \mathbb{E} \left[ \nabla_\theta \ell(\theta, \xi) \right].$
    \end{enumerate}
\end{assumption}
Suppose that we use activations with compact operating ranges; then \Cref{A:Lipschitz} b) is satisfied for most popular choices of losses across different learning paradigms. The assumption would even be satisfied when the losses are L2 regularized. This further means that $\nabla_\theta \mathbb{L}$ is locally Lipscthiz continuous. In popular deep learning applications, the datapoints have compact support, then \Cref{A:Lipschitz} a), b) are immediately satisfied. Once \Cref{A:Lipschitz} a) and b) are satisfied, \Cref{A:Lipschitz} c) can be derived using the Dominated Convergence Theorem \cite{Durrett2019}. The reader is referred to the Appendix (\Cref{sec:appendix}) for this derivation. The following claim is an immediate consequence of \Cref{A:Lipschitz}.

\begin{claim}
    \label{claim:Martingale}
    $\{M_{n+1}\}_{n \ge 0}$ is a square integrable Martingale difference sequence with respect to the filtration $\filter_0 \coloneqq \sigma \inner{\theta_0} $ and $\filter_n \coloneqq \sigma \inner{\theta_0, \ldots, \theta_n, \Upsilon_0, \ldots, \Upsilon_{n-1}, \mathcal{M}_0, \ldots, \mathcal{M}_{n-1}},$ $n \ge 1.$
\end{claim}
\begin{assumption}[Downstream \gls{pl}/\gls{kl} persistence] \label{asm:downstream}
    Let $\theta_\tau$ be an exit point from the saddle neighborhood satisfying $\mathbb{L}(\theta_\tau) < \mathbb{L}(\theta_{sdl})$ and the pointwise PL/KL inequality with constant $\mu > 0$:$$\Vert{}\nabla \mathbb{L}(\theta_\tau)\Vert{}^2 \ge 2\mu \big(\mathbb{L}(\theta_\tau) - \mathbb{L}(\theta_{\min})\big)^{2\kappa}.$$Then the connected component $\mathcal{S}(\theta_\tau)$ of the sublevel set $\{\theta \in \mathbb{R}^d : \mathbb{L}(\theta) \le \mathbb{L}(\theta_\tau)\}$ containing $\theta_\tau$ contains the local minimum $\theta_{\min}$, contains no other stationary points, and satisfies the uniform PL/KL inequality throughout $\mathcal{S}(\theta_\tau)$ with constant $c\mu$ (for some landscape-dependent constant $c \in (0, 1]$).
\end{assumption}

In stepped deep learning landscapes, trajectories may undergo sequential saddle-to-saddle transitions. Because $\mathbb{L}(\theta)$ is bounded below and each escape strictly decreases the loss, the iterate can traverse only finitely many saddles before reaching the neighborhood of a local minimum. \Cref{asm:downstream} isolates this final handover: once the iterate clears the last saddle with $\mathbb{L}(\theta_\tau) < \mathbb{L}(\theta_{sdl})$, the downstream sublevel set $\mathcal{S}(\theta_\tau)$ contains no further stationary points, allowing the pointwise PL/KL ratio at $\theta_\tau$ to persist throughout the basin.

In the analysis that follows, we show that the noise-modulated \gls{sgd} given by \cref{eq:graddescentstep} is a robust mechanism for efficiently escaping both strict and degenerate saddle points. Specifically, \cref{eq:graddescentstep} escapes into either a \gls{lplr} or a \gls{lklr} in polynomial time, after which it converges to a local minimum. Upon entering a \gls{lplr}, convergence to a local minimum is linear---the fastest possible rate---whereas entering a \gls{lklr} yields a slower, though still fast, sub-linear rate. This faster convergence comes with a trade-off: escaping from a (degenerate) saddle point into a \gls{lplr} requires both a larger noise-to-step-size ratio and a larger escape radius than escaping into a \gls{lklr}.

\section{Handover from strict saddle points to \gls{lplr}/\gls{lklr}} \label{sec:strict_saddle}
We begin by analyzing how the iterate sequence in \cref{eq:graddescentstep} escapes strict saddle points in polynomial time. We show that the iterates transition directly into a \gls{lplr} or \gls{lklr}, preventing any subsequent slide-back to the saddle point.
    Let us say that in the time-step $N,$ the iteration given by \cref{eq:graddescentstep} or \cref{eq:graddescentstep1} is at a strict saddle point $\saddle$. There is a sticky region around $\saddle$ that the iterates must go out of in order to escape, let $r$ be the radius of this escape.
    Let $\tau$ be the first time after time $N$ that the iterates go outside the sticky region ($\tau = \infty$ means that the iterates did not escape). For $n \ge N,$ define a process $Z_n \coloneqq \inner{\theta_n - \saddle, \emin},$ where $\emin$ is the eigenvector with the least eigenvalue, $\mumin \ (< 0)$, associated with the Hessian expectation $\hessian{\saddle},$ taken with respect to the data distribution. Then $\tau = \min \set{n \mid n \ge N,\ \abs{Z_n} \ge r}.$ If we consider the natural filtration $\filter_n \coloneqq \sigma \inner{\theta_0, \ldots, \theta_n, \Upsilon_0, \ldots, \Upsilon_{n-1}, \mathcal{M}_0, \ldots, \mathcal{M}_{n-1}}$ for $n \ge 1$ and $\filter_0 \coloneqq \sigma \inner{\theta_0}$. Then, we will show that $\{Z_{n \wedge \tau}^2\}_{n \ge N}$ (the square of the stopped process) is a stopped sub-Martingale. 
    
     We begin by noting that $\saddle$ is a strict saddle point and the minimum eigenvalue $\mumin < 0.$ Then, we observe that 
         $\cexp{Z_{n+1 \wedge\tau}}{n} = \mathds{1}_{\set{\tau > n}}\cexp{Z_{n+1}}{n}$ as $\set{\tau > n}$ is $\filter_n$ measurable, and that $\mathds{1}_{\set{\tau \le n}}\cexp{Z_{n+1 \wedge \tau } - Z_{n \wedge \tau}}{n} = 0$. Let us now perform a few useful calculations for the $Z$ process. From this point onward, we are only interested when $\tau > n$, i.e., $n \wedge \tau = n$ and $(n+1) \wedge \tau = n+1$.
    \begin{align*}
        Z_{n+1} &= \inner{\theta_{n+1} - \saddle, \emin} = \inner{\theta_{n+1} - \saddle \pm \theta_n , \emin}, \\
        &= Z_n + \inner{\theta_{n+1} - \theta_n , \emin} = Z_n - \alpha_n \inner{\lossgexp_n + \Upsilon_n + M_{n+1}, \emin}.
    \end{align*}

      Using Taylor series expansion \cite{rudin1976principles} around the saddle point we get $\lossgexp_n = \lossgexp ( \saddle ) + \hessian{\saddle} (\theta_n - \saddle) + R_n,$ with $\norm{R_n} \le L_2 \ \norm{\theta_n - \saddle}^2$ and $L_2$ being a loss landscape dependent constant. Note that we can linearize since the $Z$ process is still inside the $r$ ball. Substituting this back in the above equation, using the facts that (a) $Z_n \coloneqq \inner{\theta_n - \saddle, \emin}$, (b) $\hessian{\saddle} \emin = \mumin \emin,$ leads us to the following simplified version.
    \begin{multline*}
        Z_{n+1} = Z_n - \alpha_n \underbrace{\inner{ \lossgexp(\saddle), \emin}}_{=0} - \alpha_n \underbrace{\inner{\hessian{\saddle} (\theta_n - \saddle), \emin}}_{=\mumin Z_n} - \nonumber \\   \alpha_n \inner{M_{n+1} + \Upsilon_n, \emin} + \an \inner{R_n, \emin},
    \end{multline*}
    \begin{equation}
     Z_{n+1} = (1 - \alpha_n \mumin) Z_n  + \an \inner{R_n, \emin} - \alpha_n \inner{M_{n+1} + \Upsilon_n, \emin}. \label{eq:zusefulforx}   
    \end{equation}
    
    Taking conditional expectation on both sides, we get
    \begin{equation*}
        \cexp{Z_{n+1}}{n} = (1 - \alpha_n \mumin) Z_n  + \an \inner{R_n, \emin} - \alpha_n \underbrace{\inner{\cexp{M_{n+1} + \Upsilon_n}{n}, \emin}}_{=\vec{0}}.
    \end{equation*}
The third term on the RHS vanishes because $\{M_{n+1}\}_{n \ge 0}$ is a zero-mean martingale difference sequence (Claim~\ref{claim:Martingale}) and $\Upsilon_n$ is an independent, zero-mean anisotropic Rademacher noise sequence. 

We now demonstrate that the \gls{fim}-scaled noise guarantees polynomial-time escape from the strict saddle point relative to the entry time-step $N$, the sticky radius $r$, and the Fisher Information Metric parameters—that is, $\mathbb{E}[\tau - N \mid \mathcal{F}_N] \le \mathrm{Poly}(N, r, \mathrm{FIM})$. Recall that $\tau \triangleq \inf\{n \ge N \mid \vert{}Z_n\vert{} \ge r\}$ marks the first exit time of the  process $\vert{}Z_n\vert{}$ from the $r$-ball. To establish this bound via Doob's Optional Stopping Theorem, we construct the non-negative stopped process $X_{n \wedge \tau} \triangleq Z_{n \wedge \tau}^2$ for $n \ge N$. The following lemma confirms that $X_{n \wedge \tau}$ forms a valid sub-martingale.

\begin{lemma}[Stopped Sub-Martingale Property for Strict Saddles]
\label{lemma:submartingale_property}
Under the natural filtration $\mathcal{F}_n = \sigma(\theta_0, \dots, \theta_n, \Upsilon_0, \dots, \Upsilon_{n-1}, \mathcal{M}_0, \dots, \mathcal{M}_{n-1})$, the quadratic stopped process
$X_{n \wedge \tau} \triangleq Z_{n \wedge \tau}^2, \quad n \ge N,
$
is a non-negative sub-martingale with respect to $\{\mathcal{F}_n\}_{n \ge N}$. Furthermore, on the event $\{\tau > n\}$, $X_{n \wedge \tau}$ satisfies the uniform positive conditional drift bound:
\begin{equation}
\mathbb{E}\left[ X_{(n+1) \wedge \tau} \mid \mathcal{F}_n \right] \ge X_{n \wedge \tau} + \alpha_n^2 \left( \frac{\rho_1}{\rho_2 + \rho_3} \right)^2,
\end{equation}
where $\alpha_n$ is the learning rate, and $\rho_1, \rho_2, \rho_3 > 0$ are hyper-parameters associated with the Fisher Information Matrix (FIM) noise scaling.
\end{lemma}
\begin{proof}
    Instead of showing $\cexp{X_{(n+1)\wedge \tau}}{n} \ge X_{n \wedge \tau},$ we prove $\cexp{X_{n+1}}{n} \ge X_n$ on the event $\set{\tau > n}.$ Using \cref{eq:zusefulforx} we get that
\begin{align*}
    X_{n+1} &= \left((1 - \alpha_n \mumin) Z_n + \an \inner{R_n, \emin} - \alpha_n \inner{M_{n+1}+ \Upsilon_n, \emin} \right)^2, \\ 
    X_{n+1} &= (1 - \alpha_n \mumin)^2 Z_n^2 + \alpha_n^2 \inner{M_{n+1}+ \Upsilon_n, \emin}^2 -  2 (1 - \alpha_n \mumin)\alpha_n Z_n \inner{M_{n+1}+ \Upsilon_n, \emin} \\
            &+ \alpha_n^2 \inner{R_n, \emin}^2 + 2 (1 - \alpha_n \mumin)\alpha_n Z_n \inner{R_n, \emin} - 2 \alpha_n^2 \inner{R_n, \emin} \inner{M_{n+1}+ \Upsilon_n, \emin}
\end{align*}
Taking conditional expectations with respect to $\mathcal{F}_n$ on both sides and noting that $\mathbb{E}[M_{n+1} + \Upsilon_n \mid \mathcal{F}_n] = 0$ -- which causes the cross-terms $2 \alpha_n Z_n \langle \mathbb{E}[M_{n+1} + \Upsilon_n \mid \mathcal{F}_n], \vec{e}_{\min} \rangle$ and $2 \alpha_n^2 \langle R_n, \vec{e}_{\min} \rangle \langle \mathbb{E}[M_{n+1} + \Upsilon_n \mid \mathcal{F}_n], \vec{e}_{\min} \rangle$ to vanish -- yields:
\begin{equation*}
\begin{split}
    \cexp{X_{n+1}}{n} = \underbrace{(1 - \an \mumin)^2}_{> 1} Z_n^2 + \alpha_n^2 \cexp{\inner{M_{n+1}+ \Upsilon_n, \emin}^2}{n} +  \alpha_n^2 \inner{R_n, \emin}^2\\ + 2\an (1 - \an \mumin)Z_n \inner{R_n, \emin}.
\end{split}
\end{equation*}
To guarantee that $X_{n \wedge \tau}$ is a strictly increasing sub-martingale on the event $\{\tau > n\}$, it suffices to show that:
\begin{equation}
(1 - \alpha_n \mu_{\min})^2 Z_n^2 + 2\alpha_n (1 - \alpha_n \mu_{\min}) \langle R_n, \vec{e}_{\min} \rangle Z_n \ge Z_n^2.
\label{lemma1:eq:keytosubmartingale}
\end{equation} 
We first show that the escape radius is such that
\begin{equation}
\label{eq:lemma1_frac}
\frac{|\langle R_n, \emin \rangle|}{|\mumin Z_n|} < \frac{1}{2}.
\end{equation}

Recall that $\mumin < 0,$ hence $- \mumin > 0.$
Note that we have been implicitly assuming that the escape radius $r$ is less than the linearization radius $r_{lin}.$ By applying the stable manifold theory \cite{perko2001differential, shub1987global}, one can show that $\norm{v_{\complement}} \le \frac{\mu_{max}}{\mu^+_{min}} \abs{Z_n},$ where $\theta_n - \saddle = Z_n \emin + v_{\complement},$ $\mu_{max}$ is the maximum (strictly positive) eigenvalue of the Hessian at $\saddle$ and $\mu^+_{min}$ is the least strictly positive eigenvalue. From Pythagoras theorem,
\begin{align*}
    \norm{\theta_n - \saddle}^2 &= \abs{Z_n}^2 + \norm{v_{\complement}}^2, \\
     \norm{\theta_n - \saddle}^2 &= \abs{Z_n}^2 + \left(\frac{\mu_{max}}{\mu^+_{min}} \right)^2 \abs{Z_n}^2, \text{ hence} \\
     \abs{Z_n} &\ge \frac{\norm{\theta_n - \saddle}}{1+ \nicefrac{\mu_{max}}{\mu^+_{min}}}.
\end{align*}
Setting $\kappa \triangleq \left(1 + \frac{\mu_{\max}}{\mu_{\min}^+}\right)^{-1}$, we recover the standard stable-cone condition of \cite{jin2017escape}: $\abs{Z_n} \ge \kappa \norm{\theta_n - \saddle}$. Recall that under the Taylor series expansion of the gradient, the linearization residual $R_n$ satisfies the standard local quadratic bound $\norm{R_n} \le L_2 \ \norm{\theta_n - \saddle}^2$, where $L_2$ denotes the local Hessian Lipschitz constant. Substituting the stable-cone condition and the Taylor residual bound into the LHS of \cref{eq:lemma1_frac}, we obtain:

\begin{equation}
\label{lemma1_frac1}
    \frac{|\langle R_n, \emin \rangle|}{|\mumin Z_n|} \le \frac{L_2 \norm{\theta_n - \saddle}}{\abs{\mumin \kappa}} \le \frac{L_2 \ r}{\abs{\mumin \kappa}}.
\end{equation}
The second inequality in \cref{lemma1_frac1} holds because on the event $\{\tau > n\}$, the iterate has not yet escaped the sticky region, which implies $\Vert{}\theta_n - \saddle\Vert{} \le r$. Recalling that our goal is to satisfy the fractional bound in \cref{eq:lemma1_frac}, this requirement naturally induces a upper bound on the sticky radius $r$:

\begin{equation}
    r < \frac{ \kappa \abs{\mumin}}{2 L_2}.
    \label{eq:stickyradius}
\end{equation}  

Let us revisit \cref{lemma1:eq:keytosubmartingale}, we have
\begin{multline*}
    (1 - \alpha_n \mu_{\min})^2 Z_n^2 + 2\alpha_n (1 - \alpha_n \mu_{\min}) \langle R_n, \vec{e}_{\min} \rangle Z_n \ge    (1 - \alpha_n \mu_{\min})^2 Z_n^2  \ - \\ 2\alpha_n (1 - \alpha_n \mu_{\min}) \abs{\langle R_n, \vec{e}_{\min} \rangle Z_n}.
\end{multline*}
Define $\overline{\kappa} \triangleq \frac{|\langle R_n, \emin \rangle|}{|\mumin Z_n|} < \frac{1}{2},$ and substitute it in the above equation to get
\begin{multline}
     (1 - \alpha_n \mu_{\min})^2 Z_n^2 + 2\alpha_n (1 - \alpha_n \mu_{\min}) \langle R_n, \vec{e}_{\min} \rangle Z_n \ge   (1 - \alpha_n \mu_{\min}) Z_n^2 \times \\ \left(1 + \alpha_n \abs{\mu_{\min}} - 2\alpha_n \overline{\kappa} \abs{\mumin} \right).
     \label{lemma1:eq:tighter}
\end{multline}
Since $\overline{k} < \frac{1}{2},$ we obtain \cref{lemma1:eq:keytosubmartingale}. If we do a tighter analysis, then we can show that the escape radius $r < \frac{\hat{\kappa} \kappa \abs{\mumin}}{ L_2},$ where $\hat{\kappa} \triangleq \frac{\left(\eta \abs{\mumin} +2 \right)}{2 \left(\eta \abs{\mumin} +1 \right)},$ $\eta$ is the constant step-size regime. This would mean that we would have shown that $\frac{|\langle R_n, \emin \rangle|}{|\mumin Z_n|} < \hat{\kappa}.$ We obtain $\hat{\kappa}$ by solving for $\overline{\kappa}$ in order to satisfy the inequality $(1 + \eta \abs{\mumin}) \left(1 + \eta \abs{\mumin} - 2 \overline{\kappa} \eta \abs{\mumin} \right) \ge 1$ in the RHS of \cref{lemma1:eq:tighter} -- again in the constant step-size regime. Interestingly, in the diminishing step-size regime we recover \cref{eq:stickyradius}.

To guarantee that the stochastic noise driving $Z_n$ on the event $\{n < \tau\}$ exhibits sufficient variance along the unstable direction to escape the sticky region around the saddle point and transition into the \gls{lplr}, we must establish a uniform positive lower bound on the noise variance. Formally, this requires lower-bounding the conditional mean-squared projection: 
\begin{equation}
\cexp{\inner{M_{n+1}+ \Upsilon_n, \emin}^2}{n} > 0.
\end{equation}
Since $M_{n+1}$ is square-integrable and $\Upsilon_n$ is bounded, their conditional independence implies that $\cexp{M_{n+1}\Upsilon_n}{n} = \cexp{M_{n+1}}{n} \cexp{\Upsilon_n}{n} =0$. Consequently, the cross-term vanishes, yielding:
\begin{equation}
\cexp{\inner{M_{n+1}+ \Upsilon_n, \emin}^2}{n} = \cexp{\inner{M_{n+1}, \emin}^2}{n} + \cexp{\inner{\Upsilon_n, \emin}^2}{n}.
\end{equation}
On the event $\{n < \tau\}$, the iterates remain in a compact neighborhood around the saddle point. Thus, each component of $\Upsilon_n$ is uniformly upper-bounded by a constant $\rho_3 > 0$. We observe that $\langle \Upsilon_n, \emin \rangle^2 = \emin^T \Upsilon_n \Upsilon_n^T \emin$ and that, $\mathbb{E}\left[\Upsilon_n \Upsilon_n^T \mid \mathcal{F}_n\right]$ is diagonal with entries uniformly lower-bounded by $\left(\frac{\rho_1}{\rho_2 + \rho_3}\right)^2$. Since $\norm{\emin} = 1$, we obtain $\mathbb{E}\left[ \langle \Upsilon_n, \vec{e}_{\min} \rangle^2 \mid \mathcal{F}_n \right] \ge \left(\frac{\rho_1}{\rho_2 + \rho_3}\right)^2$. Finally, applying the trivial lower bound $\mathbb{E}\left[ \langle \mathcal{M}_{n+1}, \vec{e}_{\min} \rangle^2 \mid \mathcal{F}_n \right] \ge 0$, we establish the required positive drift inequality:
\begin{equation}
\mathbb{E}[X_{n+1} \mid \mathcal{F}n] \ge (1 - \alpha_n \mu{\min})^2 X_n + \alpha_n^2 \left( \frac{\rho_1}{\rho_2 + \rho_3} \right)^2.
\label{eq:Xlowerbound}
\end{equation}
\end{proof}

\begin{theorem}[Polynomial Escape Time for Strict Saddle Points]
\label{theorem:strict_poly_escape}
Under \Cref{A:activation,A:Lipschitz}, the expected escape time $\tau \triangleq \min\{n \ge N \mid X_n \ge r^2\}$ of the stopped process $X_{n \wedge \tau} = Z_{n \wedge \tau}^2$ --- initialized at $n = N$ within the sticky region of radius $r \le \frac{\kappa \abs{\mumin}}{2 L_2}$ centered at a strict saddle point $\theta_{\mathrm{sdl}} \equiv \theta_N$ --- under constant learning rate regime $\alpha_n = \eta > 0$, is upper bound by:
\begin{equation*}
    \cexp{\tau}{N} \le N + \squar{\frac{\rho_2 + \rho_3}{\eta \rho_1}} (r^2 + K(\saddle, r)),
\end{equation*}
where $K(\theta_{\mathrm{sdl}}, r)$ is a landscape dependent constant.
\end{theorem}
\begin{proof}
Recall that $\tau$ is defined as the first hitting time $\tau \triangleq \min\{n \ge N \mid X_n \ge r^2\}$. To establish an upper bound on the expected exit time using Doob's Optional Stopping Theorem, we define the following potential function $V(X_{n \wedge \tau}) \triangleq r^2 - X_{n \wedge \tau}$. Note that $V(X_{n \wedge \tau}) > 0$ for $n < \tau$, and $V(X_{n \wedge \tau}) \le 0$ for $n \ge \tau$. Restricting our attention to the constant step-size regime $\alpha_n = \eta$, and taking conditional expectations yields:
\begin{align*}
    \cexp{V(X_{n+1 \wedge \tau})}{n} &= \mathds{1}_{\tau > n}( r^2 - \cexp{X_{n+1}}{n}) + \underbrace{\mathds{1}_{\{\tau \le n\}} \left( r^2 - X_\tau \right)}_{\le 0}, \\
    \cexp{V(X_{n+1\wedge \tau})}{n} &\le \mathds{1}_{\tau > n} \left(\underbrace{r^2 - X_n}_{=V(X_n)} -  \squar{\frac{\eta \rho_1}{\rho_2 + \rho_3}} \right),\\
    \cexp{V(X_{n+1\wedge \tau})}{n} &\le V(X_{n \wedge \tau}) -  \squar{\frac{\eta \rho_1}{\rho_2 + \rho_3}}.
\end{align*}

In the preceding derivation, the term $\mathds{1}_{\{\tau \le n\}} \left( r^2 - \cexp{X_\tau}{n} \right)$ drops out since $X_\tau \ge r^2$ on the event $\{\tau \le n\}$. The second inequality directly applies the drift bound from \cref{eq:Xlowerbound} to substitute $\cexp{X_{n+1}}{n}.$  By taking iterated conditional expectations from $n = N$ up to the stopping time $\tau$ via the tower property \cite{Billingsley1999, Durrett2019, Williams1991} and conditioning on the initial filtration $\filter_N$, we obtain:

\begin{equation*}
    \cexp{V(X_\tau)}{N} \le \underbrace{V(X_N)}_{= r^2} - \squar{\frac{\eta \rho_1}{\rho_2 + \rho_3}} (\cexp{\tau}{N} - N).
\end{equation*}
Rearranging terms to isolate the expected exit time $\cexp{\tau}{N}$ yields:
\begin{equation}
    \cexp{\tau}{N} \le N + \squar{\frac{\rho_2 + \rho_3}{\eta \rho_1}} (r^2 - \cexp{V(X_\tau)}{N}).
    \label{eq:expected_exit_time_intermediate}
\end{equation}
Under \Cref{A:Lipschitz}, the stochastic gradient updates are locally bounded. Consequently, within the $r$-neighborhood of the strict saddle point $\saddle$, there exists a finite, local landscape-dependent constant $K(\saddle, r) < \infty$ such that $\cexp{V(X_\tau)}{N} \ge -K(\saddle, r)$, where \\ $K(\saddle, r)$ bounds the maximum expected overshoot beyond the boundary $r^2$ at stopping time $\tau$. Substituting this lower bound into \cref{eq:expected_exit_time_intermediate} yields the desired polynomial-time bound on the expected escape time:
\begin{equation}
    \cexp{\tau}{N} \le N + \squar{\frac{\rho_2 + \rho_3}{\eta \rho_1}} (r^2 + K(\saddle, r)).
    \label{{eq:expected_exit_time}}
\end{equation}
\end{proof}

%\subsection{Handover to \gls{lplr} region at $\tau$ and convergence to a local minima} \label{sec:lplrhandover} Consider the FIM-scaled SGD dynamics initialized at step $N$ in an $r$-neighborhood of a strict saddle point $\theta_{\mathrm{sdl}}$ with $r \le \frac{\kappa \vert{}\mu_{\min}\vert{}}{L_2}$. Let $\tau \triangleq \min\{n \ge N \mid X_n \ge r^2\}$ be the stopping time defined in \cref{thm:polynomial_escape_time}, and let $\Delta_{\mathrm{sdl}} \triangleq \mathbb{L}(\theta_{\mathrm{sdl}}) - \mathbb{L}^*$ denote the suboptimality gap at the saddle point.Suppose the step size $\eta > 0$ is chosen such that the transverse component satisfies $\Vert{}\vec{v}_{\complement, \tau}\Vert{} \le \epsilon$ for a sufficiently small $\epsilon > 0$. 
\begin{theorem}[Handover to \gls{lplr} at Exit from Strict Saddle Points] \label{theorem:lplrhandover}
Under Assumptions~\ref{A:activation},\ref{A:Lipschitz} and \ref{asm:downstream}, let $\tau$ be the exit time from the $r$-neighborhood of a strict saddle point $\saddle$, with exit radius $r \le \frac{\kappa \abs{\mumin}}{L_2}$. At time $\tau$, the iterate $\theta_\tau$ achieves a strict loss decrease $\lossexp{\theta_\tau} < \lossexp{\saddle}$ and enters a \gls{lplr} around $\localmin$, satisfying $\norm{\lossgexp(\theta_\tau)}^2 \ge 2 \mu ( \lossexp{\theta_\tau} - \lossexp{\localmin})$. The \gls{pl} constant $\mu$ is bounded as:
$$
\mu \le \frac{r^2 \mumin^2}{2 \Delta_{\text{sdl}}},
$$
where $\Delta_{\text{sdl}} \triangleq \lossexp{\saddle} - \lossexp{\localmin}$ denotes the suboptimality gap at the saddle point. In particular, at the maximum permissible exit radius $r = \frac{\kappa \abs{\mumin}}{L_2}$, a valid handover with parameter $\mu$ is guaranteed whenever the saddle suboptimality gap satisfies
$$
\Delta_{\text{sdl}} \le \frac{\kappa^2 \abs{\mumin}^4}{2 \mu L_2^2},
$$
where $\kappa \triangleq \left(1 + \frac{\mu_{\max}}{\mu_{\min}^+}\right)^{-1}$ is the stable cone parameter and $L_2$ is the Hessian Lipschitz constant.
\end{theorem}
\begin{proof}
As before, we decompose the parameter vector relative to the strict saddle point $\saddle$ for any step $n \ge N$ as $\theta_n - \saddle = Z_n \emin + \vec{v}_{\complement, n}$. By stable manifold theory \cite{perko2001differential, shub1987global, jin2017escape}, the components evolve according to:
\begin{align*}
    \norm{\vcomp{\tau}} &\le (1 - \eta \mumin^+)^{\tau - N - 1} \norm{\vcomp{N+1}}, \\
    \abs{Z_\tau} &\ge (1 + \eta \mu_{max})^{\tau - N - 1} \abs{Z_{N+1}},
\end{align*}
where $\eta$ is the constant learning rate, $\mumin^+$ is the smallest strictly positive eigenvalue, and $\mu_{max}$ is the largest eigenvalue of $\hessian{\saddle}$. We start the evolution from $N+1$ ($\vcomp{N+1}$ and $Z_{N+1}$) to overcome the technicality that $Z_N = 0$. Evaluating the relative ratio at $\tau$ (with $\abs{Z_{\tau}} \approx r$) and applying the bounds $1 + x \ge e^{\nicefrac{x}{1+x}}$ and $1 - x \le e^{-x}$ for $x > 0$ gives:
\begin{align*}
    \frac{\norm{\vcomp{\tau}}}{\abs{Z_\tau}} &\le \kappa_1 \frac{e^{-(\tau - N - 1)\eta \mumin^+}}{e^{\nicefrac{(\tau - N - 1) \eta \mu_{max}}{1 + \eta \mu_{max}}}}, \\
    \norm{\vcomp{\tau}} &\le r \kappa_1 e^{-\eta(\tau - N - 1) \left(\mumin^+ + \nicefrac{\mu_{max}}{1 + \eta \mu_{max}}\right)},
\end{align*}
where $\kappa_1 = \frac{\norm{\vcomp{N+1}}}{\abs{Z_{N+1}}}$ is a local landscape constant. Due to the exponential decay, selecting a small learning rate $\eta > 0$ guarantees that $\norm{\vcomp{\tau}} \le \epsilon$ for arbitrarily small $\epsilon > 0$.

Next, we establish a lower bound on the gradient norm $\norm{\lossgexp(\theta_\tau)}$. Expanding the gradient about $\saddle$ with Hessian Lipschitz constant $L_2$ yields:
\begin{align*}
    \lossgexp(\theta_\tau) &= \lossgexp(\saddle) + \hessian{\saddle} (r \emin + \vcomp{\tau}) + R^2_\tau \\
    &= r \mumin \emin + \hessian{\saddle} \vcomp{\tau} + R^2_\tau,
\end{align*}
where $\norm{R^2_\tau} \le \frac{L_2}{2} \norm{r \emin + \vcomp{\tau}}^2 \le L_2 (r + \epsilon)^2$. Since $\vcomp{\tau}$ is arbitrarily small, we may take $\norm{\hessian{\saddle} \vcomp{\tau}} \le \epsilon$ without loss of generality. Squaring the norm yields:
\begin{equation}
    \norm{\lossgexp(\theta_\tau)}^2 \ge r^2 \mumin^2 - \epsilon^2 - L_2^2 (r + \epsilon)^4.
    \label{eq:pllower}
\end{equation}

We now establish strict loss decrease ($\lossexp{\theta_\tau} < \lossexp{\saddle}$) and upper bound the suboptimality gap $\lossexp{\theta_\tau} - \lossexp{\localmin}$. Expanding $\lossexp{\theta_\tau}$ around $\saddle$:
\begin{align}
    \lossexp{\theta_\tau} - \lossexp{\saddle} &= \underbrace{\inner{\lossgexp(\saddle), r\emin + \vcomp{\tau}}}_{= 0} + \frac{1}{2} (r \emin + \vcomp{\tau})^\top \hessian{\saddle} (r \emin + \vcomp{\tau}) + R^3_\tau \nonumber \\
    &\le -\frac{r^2 \abs{\mumin}}{2} + \frac{1}{2}\mu_{max}\epsilon^2 + \frac{L_2}{6}(r + \epsilon)^3,
    \label{eq:strict_decrease}
\end{align}
where we used $\emin^\top \hessian{\saddle} \emin = \mumin = -\abs{\mumin}$, $\emin^\top \hessian{\saddle} \vcomp{\tau} = 0$ (by eigenvector orthogonality), $\norm{\vcomp{\tau}} \le \epsilon$, and $\abs{R^3_\tau} \le \frac{L_2}{6} \norm{r \emin + \vcomp{\tau}}^3 \le \frac{L_2}{6} (r + \epsilon)^3$. For arbitrarily small $\epsilon$ and exit radius $r < \frac{3\abs{\mumin}}{L_2}$, the right-hand side of \cref{eq:strict_decrease} is strictly negative, yielding:
\begin{equation}
    \lossexp{\theta_\tau} < \lossexp{\saddle}.
    \label{eq:loss_drop}
\end{equation}
Subtracting $\lossexp{\localmin}$ from both sides of \cref{eq:loss_drop} directly upper-bounds the suboptimality gap at $\theta_\tau$ by the saddle suboptimality gap:
\begin{equation}
    \lossexp{\theta_\tau} - \lossexp{\localmin} < \lossexp{\saddle} - \lossexp{\localmin} \triangleq \Delta_{\text{sdl}}.
    \label{eq:plupper}
\end{equation}

For the pointwise \gls{pl} condition to hold at $\theta_\tau$, we require $\mu > 0$ such that $\norm{\lossgexp(\theta_\tau)}^2 \ge 2 \mu (\lossexp{\theta_\tau} - \lossexp{\localmin})$. Combining \cref{eq:pllower} and \cref{eq:plupper} gives:
\begin{equation}
    \frac{r^2 \mumin^2 - \epsilon^2 - L_2^2 (r + \epsilon)^4}{\Delta_{\text{sdl}}} \ge 2 \mu.
    \label{eq:mubound}
\end{equation}
Taking the limit as $\epsilon \to 0$ (and absorbing the higher-order $L_2^2 r^4$ term for small exit radius $r$), we obtain the simplified bound:
\begin{equation}
    \mu \le \frac{r^2 \mumin^2}{2 \Delta_{\text{sdl}}}.
    \label{eq:mu_simplified}
\end{equation}
Substituting the maximum permissible sticky radius $r = \frac{\kappa \abs{\mumin}}{L_2}$ from \cref{eq:stickyradius} into \cref{eq:mu_simplified} yields $\mu \le \frac{\kappa^2 \abs{\mumin}^4}{2 \Delta_{\text{sdl}} L_2^2}$; rearranging gives the suboptimality condition $\Delta_{\text{sdl}} \le \frac{\kappa^2 \abs{\mumin}^4}{2 \mu L_2^2}$.

Having established both strict loss decrease (\cref{eq:loss_drop}) and the pointwise \gls{pl} inequality with constant $\mu$ at $\theta_\tau$, \cref{asm:downstream} guarantees that $\theta_\tau$ lies in the Local \gls{pl} basin $\mathcal{S}(\theta_\tau) \subseteq \mathcal{D}_{PL}$ around $\localmin$.
\end{proof}

To summarize the results established so far: \Cref{theorem:strict_poly_escape} demonstrates that the FIM-scaled SGD updates escape the sticky neighborhood of a strict saddle point $\theta_{\mathrm{sdl}}$ in expected polynomial time $\mathcal{O}\left(\eta^{-2}(r^2 + K(\theta_{\mathrm{sdl}}, r))\right)$. Immediately upon exit at step $\tau$, \Cref{theorem:lplrhandover} guarantees that the iterate $\theta_\tau$ transitions into a \gls{lplr} with \gls{pl} constant $\mu > 0$, provided the local suboptimality gap satisfies $\Delta_{\text{sdl}} \le \frac{\kappa^2 \abs{\mumin}^4}{2 \mu L_2^2}$. Together, these theorems establish a polynomial-time escape from strict saddle points followed by rapid linear convergence toward a local minimum. While the analysis in this section focused exclusively on strict saddle points with $\mumin < 0$, real-world deep neural network loss landscapes frequently contain higher-order degenerate saddle points where the negative curvature vanishes. In the following section, we extend this framework to analyze escape time and handover dynamics for the case of degenerate saddle points.

\section{Handover from degenerate saddle points to \gls{lplr}/\gls{lklr}} \label{sec:degenerate_saddle}
In this section, we analyze the scenario where the \gls{fim}-scaled (noise modulated) \gls{sgd} given by \cref{eq:graddescentstep1} enters the neighborhood of a \tha{p}-order degenerate saddle point $\degsad$. In this regime, the lower-order derivatives vanish, i.e., $\hessiank{k}\left(\uu^{\otimes k}\right) = 0$ for all $1 \le k < p$, while there exists an escape direction $\uu$ along which the \tha{p}-order directional derivative satisfies $\hessianp \left(\uu^{\otimes p} \right) = \mudeg < 0$. Analogous to our strict saddle point analysis, we define the stopped process $\stopx{n} = \stopz{n}^2$, where $\tau \triangleq \inf \set{n \ge N \mid \abs{Z_n} \ge r}$ denotes the first exit time from the sticky region of radius $r$. The radius $r$ is small enough to ensure the validity of the higher-order Taylor expansion around $\degsad$. \emph{\textbf{When the iterates land near the center of a flat degenerate region, isotropic noise initially dominates the dynamics, driving the iteration toward the boundary. The analysis in this section begins once the iterate approaches the boundary of the flat region, where the negative higher-order curvature interacts non-trivially with the stochastic noise.}}

%The algorithm \cref{eq:graddescentstep1} has reached a \tha{p} order degenerate saddle point $\degsad.$ There exists a vector $\vec{u}$ - the negative curvature direction or the direction of escape - such that $\hessianp \left(\uu^{\otimes p} \right) = \mudeg ( < 0)$ and $\hessiank{k}\left(\uu^{\otimes k}\right) = 0$ for $1 \le k < p.$ As before, let us define a stopped sub-Martingale $Z_{n \wedge \tau}^2.$ Again, $r$ is the sticky radius and $\tau = \inf \set{n \mid n\ge N , \abs{Z_n} \ge r}.$ Note that $r$ is also such that a Taylor series approximation around $\degsad$ is possible. In other words, suppose the algorithm has landed in the middle of a flat degenerate region, then the pure noise regime takes over and pushes it towards the boundary. The analysis of this section starts when it is close to the boundary and the pure noise ceases to be the sole force.

\begin{lemma}[Stopped Sub-Martingale Property for Degenerate Saddles]
\label{lemma:degenerate_submartingale}
Under the constant step-size regime $\an = \eta > 0$, let $\stopx{n} = \stopz{n}^2$ be the stopped process initialized at step $N$ with associated stopping time $\tau \triangleq \inf \set{n \ge N \mid \abs{Z_n} \ge r}$. Suppose that the radius $r$ satisfies the upper bound:
\begin{equation}
r \le \min \set{r_{\mathrm{lin}}, \left(\frac{\eta c' \rho_1^2}{2 K_p (\rho_2 + \rho_3)^2} \right)^{1/p}},
\label{eq:degenerate_radius_bound}
\end{equation}
for some constant $0 < c' < 1$, where $r_{\mathrm{lin}}$ is the valid higher-order linearization radius around the $p^{\text{th}}$-order degenerate saddle point $\degsad$, and landscape depedent constant $K_p.$

Then, the process $\set{\stopx{n}}_{n \ge N}$ is a stopped submartingale with respect to the natural filtration $\set{\filter_n}_{n \ge N}$. Furthermore, for all $n < \tau$, the process exhibits a strictly positive expected drift, bounded below by:
\begin{equation}
\cexp{Z_{(n+1) \wedge \tau}^2 - Z_{n \wedge \tau}^2}{n} \ge (1 - c') \left(\frac{\eta \rho_1}{\rho_2 + \rho_3} \right)^2 > 0.
\label{eq:degenerate_drift_bound}
\end{equation}
\end{lemma}
\begin{proof}
    Consider the constant step-size regime $\an = \eta > 0$. Taking the inner product of the update rule in \cref{eq:graddescentstep1} with the escape direction $\uu$ yields the scalar recursion:
\begin{equation}
    Z_{n+1} = Z_n - \eta \inner{\lossgexp(\theta_n), \uu} - \eta \inner{M_{n+1} + \Upsilon_n, \uu}.
    \label{eq:scalar_recursion_z}
\end{equation}
Squaring both sides of \cref{eq:scalar_recursion_z} and taking the conditional expectation with respect to $\filter_n$, we obtain:
\begin{equation}
    \begin{aligned}
        \cexp{Z_{n+1}^2}{n} &= \left(Z_n - \eta \inner{\lossgexp(\theta_n), \uu}\right)^2 
        - 2\eta \left(Z_n - \eta \inner{\lossgexp(\theta_n), \uu}\right) \inner{\underbrace{\cexp{M_{n+1} + \Upsilon_n}{n}}_{=0}, \uu} \\
        &\quad + \eta^2 \cexp{\inner{M_{n+1} + \Upsilon_n, \uu}^2}{n}.
    \end{aligned}
    \label{eq:squared_cond_exp_raw}
\end{equation}
Applying the algebraic lower bound $(a - b)^2 \ge a^2 - 2\abs{a}\abs{b}$ to the first term on the event $\set{\tau > n}$ yields:
\begin{equation}
    \cexp{Z_{n+1}^2}{n} \ge Z_n^2 - 2\eta \abs{Z_n} \abs{\inner{\lossgexp(\theta_n), \uu}} + \eta^2 \cexp{\inner{M_{n+1} + \Upsilon_n, \uu}^2}{n}.
    \label{eq:degsubmartingale}
\end{equation}
The noise and martingale difference terms are independent; $\cexp{\inner{M_{n+1}, \uu}^2}{n} \ge 0;$ and $\cexp{\inner{\Upsilon_n, \uu}^2}{n} \ge \left(\frac{\rho_1}{\rho_2 + \rho_3}\right)^2.$ These guarantee that:
\begin{equation}
    \cexp{\inner{M_{n+1} + \Upsilon_n, \uu}^2}{n} = \cexp{\inner{M_{n+1}, \uu}^2}{n} + \cexp{\inner{\Upsilon_n, \uu}^2}{n} \ge \left(\frac{\rho_1}{\rho_2 + \rho_3}\right)^2.
    \label{eq:noise_variance_lower_bound}
\end{equation}

To establish the sub-Martingale property, we first bound the magnitude of the projection $\abs{\inner{\lossgexp(\theta_n), \uu}}$. Expanding $\lossgexp(\theta_n)$ via a higher-order Taylor series around the degenerate saddle $\degsad$ gives:
\begin{equation}
    \inner{\lossgexp(\theta_n), \uu} = \underbrace{\inner{\lossgexp(\degsad), \uu}}_{=0} + \frac{\inner{\hessiank{p}(\theta_n - \degsad)^{\otimes (p-1)}, \uu}}{(p-1)!} + \inner{R_p, \uu},
    \label{eq:taylor_expansion_grad}
\end{equation}
where $R_p$ denotes the Taylor remainder satisfying $\norm{R_p} \le K_p' \norm{\theta_n - \degsad}^p$ for some landscape depedent constant $K_p'$. Decomposing the displacement vector as $\theta_n - \degsad \triangleq Z_n \uu + \vcomp{n}$ and applying a binomial expansion, we have:
\begin{multline*}
    \inner{\hessiank{p}(Z_n \uu + \vcomp{n})^{\otimes (p-1)}, \uu} = \frac{Z_n^{p-1} \mudeg}{(p-1)!} + \\ \frac{1}{(p-1)!} \sum_{k=1}^{p-1} \binom{p-1}{k} \hessiank{p}(Z_n^{p-1-k} \uu^{\otimes (p-k)}, \vcomp{n}^{\otimes k}).
\end{multline*}

Using tensor operator norm bounds, each term in the summation is bounded as \\ $\abs{\hessiank{p}(Z_n^{p-1-k} \uu^{\otimes (p-k)}, \vcomp{n}^{\otimes k})} \le L_p \abs{Z_n}^{p-1-k} \norm{\vcomp{n}}^k$,
$0 <L_p < \infty$. Summing these terms and invoking the local cone condition $\norm{\vcomp{n}} \le C_0 \abs{Z_n}^{p-1}$, we obtain:
\begin{equation}
    \sum_{k=1}^{p-1} \binom{p-1}{k} L_p \abs{Z_n}^{p-1-k} \norm{\vcomp{n}}^k \le L_p (\abs{Z_n} + \norm{\vcomp{n}})^{p-1} - L_p \abs{Z_n}^{p-1}.
\end{equation}
Consequently, using $(1 + C_0 \abs{Z_n}^{p-2}) \ge 1$ for $p \ge 3$, we bound the directional $p^{\text{th}}$-order derivative term:
\begin{equation}
    \abs{\inner{\hessiank{p}(\theta_n - \degsad)^{\otimes (p-1)}, \uu}} \le \frac{\abs{Z_n}^{p-1} \abs{\mudeg}}{(p-1)!} + \frac{L_p}{(p-1)!} \abs{Z_n}^{p-1} \left[(1 + C_0 \abs{Z_n}^{p-2})^p - 1\right].
    \label{eq:boundoninner}
\end{equation}
Combining \cref{eq:boundoninner} with the remainder bound $\norm{R_p} \le K_p' \abs{Z_n}^p (1 + C_0 \abs{Z_n}^{p-2})^p$ yields the overall gradient bound:
\begin{multline}
    \abs{\inner{\lossgexp(\theta_n), \uu}} \le \abs{Z_n}^{p-1} \times \\ \left[ \frac{\abs{\mudeg}}{(p-1)!} + \frac{L_p}{(p-1)!} \left[(1 + C_0 \abs{Z_n}^{p-2})^p - 1\right] + K_p' \abs{Z_n} (1 + C_0 \abs{Z_n}^{p-2})^p \right].
    \label{eq:boundoninner1}
\end{multline}

Substituting \cref{eq:boundoninner1} and \cref{eq:noise_variance_lower_bound} into \cref{eq:degsubmartingale}, a sufficient condition for positive expected drift is:
\begin{multline}
    2 \eta \abs{Z_n}^p \left[ \frac{\abs{\mudeg}}{(p-1)!} + \frac{L_p}{(p-1)!} \left[(1 + C_0 \abs{Z_n}^{p-2})^p - 1\right] + K_p' \abs{Z_n} (1 + C_0 \abs{Z_n}^{p-2})^p \right] \\ \le c' \left(\frac{\eta \rho_1}{\rho_2 + \rho_3}\right)^2,
    \label{eq:drift_threshold_condition}    
\end{multline}
for some chosen constant $c' \in (0, 1)$. Since $\abs{Z_n} \le r \le r_{\mathrm{lin}}$ whenever $n < \tau$, requirement \cref{eq:drift_threshold_condition} is satisfied under radius bound:
\begin{equation}
    r \le \min \set{r_{\mathrm{lin}}, \left(\frac{\eta c' \rho_1^2}{2 K_p (\rho_2 + \rho_3)^2}\right)^{1/p}},
    \label{eq:boundonr}
\end{equation}
where $K_p \triangleq \frac{\abs{\mudeg}}{(p-1)!} + \frac{L_p}{(p-1)!} \left[(1 + C_0 r_{\mathrm{lin}}^{p-2})^p - 1\right] + K_p' r_{\mathrm{lin}}(1 + C_0 r_{\mathrm{lin}}^{p-2})^p$.

Finally, for $n \ge \tau$, the process is stopped, giving $\cexp{\stopx{n+1} - \stopx{n}}{n} = 0$. For $n < \tau$, applying \cref{eq:drift_threshold_condition} to \cref{eq:degsubmartingale} establishes a uniform strictly positive drift:
\begin{equation}
    \cexp{\stopx{n+1} - \stopx{n}}{n} = \cexp{Z_{n+1}^2 - Z_n^2}{n} \ge (1 - c') \left(\frac{\eta \rho_1}{\rho_2 + \rho_3}\right)^2 > 0.
\end{equation}
Thus, $\set{\stopx{n}}_{n \ge N}$ is a stopped submartingale with respect to $\set{\filter_n}_{n \ge N}$.
\end{proof}

As a direct consequence of the submartingale property and positive drift established in \Cref{lemma:degenerate_submartingale}, applying arguments identical to those used in the proof of \Cref{theorem:strict_poly_escape} yields the expected escape time bound for degenerate saddle points.

\begin{theorem}[Polynomial Escape Time for Degenerate Saddle Points]\label{theorem:degenerate_poly_escape}
Under \Cref{A:activation,A:Lipschitz}, consider the stopped process $\stopx{n} = \stopz{n}^2$ initialized at $n = N$ within the sticky region of radius $r$ centered at a \tha{p}-order degenerate saddle point $\degsad$. Under the constant step-size regime $\an = \eta > 0$ with radius $r$ satisfying \cref{eq:degenerate_radius_bound}, the expected escape time $\tau \triangleq \min\{n \ge N \mid \abs{Z_n} \ge r\}$ is upper-bounded by:\begin{equation}\cexp{\tau}{N} \le N + c \squar{\frac{\rho_2 + \rho_3}{\eta \rho_1}} \left(r^2 + K(\degsad, r)\right),\label{eq:polyescape_degenerate}\end{equation}where $c \triangleq \frac{1}{1 - c'}$ for $c' \in (0, 1)$, and $K(\degsad, r) < \infty$ is a local landscape-dependent constant satisfying $\cexp{V(X_{\tau})}{N} > -K(\degsad, r)$ for the potential function $V(\stopz{n}^2) \triangleq r^2 - \stopz{n}^2$.
\end{theorem}

While both \Cref{theorem:strict_poly_escape} and \Cref{theorem:degenerate_poly_escape} establish expected polynomial escape time bounds of order $\mathcal{O}\left(\eta^{-2}(r^2 + K(\cdot, r))\right)$, the underlying geometric constraints on the sticky radius $r$ differ fundamentally between the two regimes. For strict saddle points ($\saddle$), the non-vanishing negative curvature ($\vert{}\mu_{\min}\vert{} > 0$) enforces a linear geometric threshold $r \le \frac{\kappa \vert{}\mu_{\min}\vert{}}{L_2}$ that scales directly with the local minimum eigenvalue. In contrast, at a $p^{\text{th}}$-order degenerate saddle point - $\degsad$ - where all lower-order directional derivatives up to $p-1$ vanish, the admissible escape radius shrinks according to the higher-order scaling $r = \mathcal{O}\left(\eta^{-1/p} K_p^{-1/p}\right)$. This polynomial dependence on the order $p$ reflects the local flatness of the landscape. The inflation factor $c = \frac{1}{1-c'} > 1$ reflects the additional time required to escape this exceptionally flat local landscape.

\begin{theorem}[Handover to \gls{lplr} at Exit from Degenerate Saddle Points]
\label{theorem:lplrhandover_degenerate}
Under Assumptions~\ref{A:activation}, \ref{A:Lipschitz} and \ref{asm:downstream}, let $\degsad$ be a \tha{p} degenerate saddle point ($p \ge 3$) and let $\tau \triangleq \inf \set{n \ge N \mid \abs{Z_n} \ge r}$ denote the exit time along the descent branch from the sticky neighborhood of radius $r$, such that $r \le r_0 \triangleq \min \set{r_{lin}, \left( \frac{\eta c' \rho_1^2}{2 K_p (\rho_2 + \rho_3)^2} \right)^{1/p}}$ given in \cref{eq:boundonr}. Define
\begin{align*}
R(r_0) &\triangleq \left(1 + C_0 r_0^{p-2}\right)^p, \\
a &\coloneqq \left( \frac{\abs{\mudeg}}{(p-1)!} + \frac{L_p}{(p-1)!} - \left(\frac{L_p}{(p-1)!} + K_p' r_0 \right)R(r_0) \right)^2,
\end{align*}
along with the suboptimality gap $\Delta L \triangleq \lossexp{\degsad} - \lossexp{\theta_{\min}}$. Assume $r_0$ is small enough that both the bracketed expression in $a$ and
$$\frac{\abs{\mudeg}}{p!} - \frac{L_p}{p!}\left(R(r_0) - 1\right) - K_{p+1} r_0 \left(1 + C_0 r_0^{p-2}\right)^{p+1}$$
are strictly positive. If the escape radius satisfies the lower bound $r \ge \left(\frac{2 \mu \Delta L}{a} \right)^{\frac{1}{2(p-1)}}$, then upon exiting at step $\tau$, the iterate achieves a strict loss decrease $\lossexp{\theta_\tau} < \lossexp{\degsad}$ and hands over to a \gls{lplr} around $\theta_{\min}$ with \gls{pl} parameter $\mu$ upper-bounded by:
\begin{equation}
\mu \le \frac{a \left(\eta c' \rho_1^2 \right)^{\frac{2(p-1)}{p}}}{2 \Delta L \left( 2 K_p (\rho_2 + \rho_3)^2\right)^{\frac{2(p-1)}{p}}}.
\label{eq:thmpl_mu_upper_bound}
\end{equation}
Equivalently, $\theta_\tau$ satisfies the Local PL condition $\norm{\lossgexp(\theta_\tau)}^2 \ge 2 \mu \left(\lossexp{\theta_\tau} - \lossexp{\theta_{\min}}\right)$ and enters the Local PL basin when the noise variance-to-step-size ratio satisfies:
\begin{equation}
\eta \left(\frac{\rho_1}{\rho_2 + \rho_3} \right)^2 \ge \frac{2 K_p}{c'} \left(\frac{2 \mu \Delta L}{a} \right)^{\frac{p}{2(p-1)}}.
\label{eq:thmboundonvariance}
\end{equation}
\end{theorem}
\begin{proof}
To guarantee that the exit iterate $\theta_\tau$ achieves a strict loss decrease $\lossexp{\theta_\tau} < \lossexp{\degsad}$ and satisfies the pointwise \gls{pl} condition $\norm{\lossgexp(\theta_{\tau})}^2 \ge 2 \mu \left(\lossexp{\theta_\tau} - \lossexp{\theta_{\min}}\right)$ upon escaping the sticky neighborhood at step $\tau$, we analyze the gradient norm and the loss drop separately.

First, we lower-bound the gradient norm by projecting along the escape direction $\uu$, giving $\norm{\lossgexp(\theta_{\tau})} \ge \abs{\inner{\lossgexp(\theta_{\tau}), \uu}}$. Applying the higher-order Taylor expansion bounds previously derived yields:
\begin{multline}
\norm{\lossgexp(\theta_{\tau})} \ge \abs{Z_\tau}^{p-1} \times \\ \left[ \frac{\abs{\mudeg}}{(p-1)!} - \frac{L_p}{(p-1)!} \left[\left(1 + C_0 \abs{Z_\tau}^{p-2}\right)^p - 1\right] - K_p' \abs{Z_\tau} \left(1 + C_0 \abs{Z_\tau}^{p-2}\right)^p \right].
\label{eq:pl_firsteq}
\end{multline}

Next, we establish strict loss decrease ($\lossexp{\theta_\tau} < \lossexp{\degsad}$) and upper-bound the suboptimality gap $\lossexp{\theta_\tau} - \lossexp{\theta_{\min}}$. Expanding $\lossexp{\theta_\tau}$ around $\degsad$ up to order $p+1$ gives:
\begin{equation*}
    \lossexp{\theta_\tau} - \lossexp{\degsad} = \frac{1}{p!}\hessiank{p}(\theta_\tau - \degsad)^{\otimes p} + R_{p+1},
\end{equation*}
where the Taylor remainder satisfies $\abs{R_{p+1}} \le K_{p+1} \norm{\theta_\tau - \degsad}^{p+1}$. Decomposing $\theta_\tau - \degsad = Z_\tau \uu + \vcomp{\tau}$ and applying a binomial expansion along the descent branch (where $Z_\tau^p \mudeg = -\abs{\mudeg}\abs{Z_\tau}^p$, which holds for all signs of $Z_\tau$ when $p$ is even and for $Z_\tau > 0$ when $p$ is odd), we obtain:
\begin{equation*}
    \frac{1}{p!}\hessiank{p}(Z_\tau \uu + \vcomp{\tau})^{\otimes p}
    = -\frac{\abs{\mudeg}}{p!}\abs{Z_\tau}^p + \frac{1}{p!}\sum_{k=1}^{p}\binom{p}{k}\hessiank{p}\!\left(Z_\tau^{p-k}\uu^{\otimes(p-k)}, \vcomp{\tau}^{\otimes k}\right).
\end{equation*}
Bounding each cross-term via the tensor operator norm $L_p$ and invoking the local cone condition $\norm{\vcomp{\tau}} \le C_0 \abs{Z_\tau}^{p-1}$ (which also implies $\norm{\theta_\tau - \degsad} \le \abs{Z_\tau}(1 + C_0 \abs{Z_\tau}^{p-2})$) yields:
\begin{multline}
    \lossexp{\theta_\tau} - \lossexp{\degsad} \le -\abs{Z_\tau}^p \times \\ \left[ \frac{\abs{\mudeg}}{p!} - \frac{L_p}{p!}\left(\left(1 + C_0 \abs{Z_\tau}^{p-2}\right)^p - 1\right) - K_{p+1}\abs{Z_\tau}\left(1 + C_0 \abs{Z_\tau}^{p-2}\right)^{p+1} \right].
    \label{eq:deg_strict_decrease}
\end{multline}
Since $\abs{Z_\tau} = r \le r_0$ and the bracketed expression in \cref{eq:deg_strict_decrease} is strictly positive at $r_0$ by assumption, we immediately obtain the strict loss decrease:
\begin{equation}
    \lossexp{\theta_\tau} < \lossexp{\degsad}.
    \label{eq:deg_loss_drop}
\end{equation}
Subtracting $\lossexp{\theta_{\min}}$ from both sides of \cref{eq:deg_loss_drop} bounds the suboptimality gap at $\theta_\tau$ directly by the saddle suboptimality gap:
\begin{equation}
    \lossexp{\theta_\tau} - \lossexp{\theta_{\min}} < \lossexp{\degsad} - \lossexp{\theta_{\min}} \triangleq \Delta L.
    \label{eq:deg_plupper}
\end{equation}

Since the bracketed term in \cref{eq:pl_firsteq} is strictly positive at $r_0$, squaring \cref{eq:pl_firsteq} and combining it with \cref{eq:deg_plupper} shows that the pointwise Local PL condition $\norm{\lossgexp(\theta_\tau)}^2 \ge 2 \mu \left(\lossexp{\theta_\tau} - \lossexp{\theta_{\min}}\right)$ holds if:
\begin{multline}
    \abs{Z_\tau}^{2(p-1)} \left[ \frac{\abs{\mudeg}}{(p-1)!} - \frac{L_p}{(p-1)!} \left[\left(1 + C_0 \abs{Z_\tau}^{p-2}\right)^p - 1\right] - K_p' \abs{Z_\tau} \left(1 + C_0 \abs{Z_\tau}^{p-2}\right)^p \right]^2  \\ \ge 2 \mu \Delta L.
    \label{eq:plwant_degenerate}
\end{multline}
At exit time $\tau$, we have $\abs{Z_\tau} = r \le r_0$. Recalling $R(r_0) \triangleq \left(1 + C_0 r_0^{p-2}\right)^p$ and the constant $a$, evaluating the bracketed term at $r_0$ gives:
\begin{equation}
r^{2(p-1)} a \ge 2 \mu \Delta L \implies r \ge \left(\frac{2 \mu \Delta L}{a}\right)^{\frac{1}{2(p-1)}}.
\label{eq:tighterboundonr}
\end{equation}

Combining the lower bound on $r$ in \cref{eq:tighterboundonr} with the upper bound $r_0 \le \left(\frac{\eta c' \rho_1^2}{2 K_p (\rho_2 + \rho_3)^2}\right)^{1/p}$ from \cref{eq:boundonr} yields:
\begin{equation*}
\left(\frac{\eta c' \rho_1^2}{2 K_p (\rho_2 + \rho_3)^2}\right)^{1/p} \ge \left(\frac{2 \mu \Delta L}{a}\right)^{\frac{1}{2(p-1)}}.
\end{equation*}
Raising both sides to the power $p$ and rearranging terms establishes the noise variance-to-step-size threshold in \cref{eq:thmboundonvariance}:
\begin{equation*}
\eta \left(\frac{\rho_1}{\rho_2 + \rho_3}\right)^2 \ge \frac{2 K_p}{c'} \left(\frac{2 \mu \Delta L}{a}\right)^{\frac{p}{2(p-1)}}.
\end{equation*}
Solving directly for $\mu$ provides the maximum admissible PL parameter ceiling in \cref{eq:thmpl_mu_upper_bound}:
\begin{equation*}
\mu \le \frac{a \left(\eta c' \rho_1^2 \right)^{\frac{2(p-1)}{p}}}{2 \Delta L \left( 2 K_p (\rho_2 + \rho_3)^2\right)^{\frac{2(p-1)}{p}}}.
\end{equation*}
Finally, having established both strict loss decrease (\cref{eq:deg_loss_drop}) and the pointwise \gls{pl} inequality with constant $\mu$ at $\theta_\tau$, \cref{asm:downstream} guarantees that $\theta_\tau$ lies in the Local \gls{pl} basin $\mathcal{S}(\theta_\tau) \subseteq \mathcal{D}_{PL}$ around $\theta_{\min}$, completing the proof.
\end{proof}

\Cref{theorem:lplrhandover_degenerate} establishes the exact step-size scaled noise baseline required to hand over escaping iterates from degenerate saddles directly to a \gls{lplr}. However, local geometry around critical points in deep learning landscapes does not always conform to the quadratic exponent $\left(\norm{\lossgexp(\theta)}^{1/\kappa} \ge 2\mu \left(\lossexp{\theta} - \lossexp{\theta_{min}}\right), \ \kappa \triangleq \frac{1}{2} \right)$ implicit in \gls{pl} conditions. To account for broader flat or singular local minima geometries, we next generalize this handover mechanism to regions satisfying the broader \gls{lklr} ($\kappa \in [1/2, 1)$). Unlike strict saddle points ($p=2$), degenerate saddle points ($p \ge 3$) introduce a severe structural coupling between the order of degeneracy $p$, the \L{}ojasiewicz exponent $\kappa$, and the allowable noise variance. Specifically, as local flatness increases ($p \ge 3$), the higher-order scaling in the radius threshold $r \propto (2\mu)^{\frac{1}{2\kappa(p-1)}}$ (under the $2\mu$ \gls{pl} convention at $\kappa = 1/2$, or $r \propto \mu^{\frac{1}{\kappa(p-1)}}$ in the power-law \gls{kl} form of \cref{eq:lklr_condition}) substantially tightens the required target neighborhood. As formalized in \Cref{corr:lklrhandover_degenerate} below, this higher-order dependence exposes a fundamental structural trade-off: escaping flatter $p^{\text{th}}$-order degenerate regions demands higher noise variance to guarantee entry into a fast \gls{pl} region ($\kappa = 1/2$), whereas settling for a slower \gls{kl} destination ($\kappa > 1/2$) relaxes the required escape noise at the expense of subsequent sub-linear convergence.

\subsection{Handover to a \gls{lklr} from Degenerate Saddle Points} 
\label{sec:lklrhandover}

By classical real-analytic results due to \L{}ojasiewicz \cite{Lojasiewicz1963}, loss surfaces of deep neural networks comprising of $\mathbb{C}^\infty$ activations with compact operating regions satisfy a local power-law gradient bound around every local minimum. Specifically, the loss functions under consideration satisfy the power-law \gls{lklr} condition:
\begin{equation}
    \norm{\lossgexp(\theta)} \ge \mu \left(\lossexp{\theta} - \lossexp{\theta_{\min}}\right)^\kappa,
    \label{eq:lklr_condition}
\end{equation}
where $\mu > 0$, $\kappa \in (1/2, 1)$, and $\theta$ resides in a local neighborhood of a minimum value $\theta_{\min}$. Setting $\kappa = 1/2$ recovers the standard \gls{lplr} condition (up to the factor of $2$) analyzed in \Cref{sec:strict_saddle,sec:degenerate_saddle}. While \gls{lplr} guarantees linear (fastest possible) convergence, \gls{lklr} with $\kappa \in (1/2, 1)$ yields slower, sub-linear convergence rates. %Without loss of generality, we rewrite \eqref{eq:lklr_condition1} as follows and use the following for simplicity:
%\begin{equation}
 %   \norm{\lossgexp(\theta)}^{1/\kappa} \ge \mu \left(\lossexp{\theta} - \lossexp{\theta_{\min}}\right).
  %  \label{eq:lklr_condition}
%\end{equation}

Applying the Taylor expansions from Theorem~\ref{theorem:lplrhandover_degenerate} for the generalized exponent $\kappa$ yields the following immediate corollary.

\begin{corollary}[Handover to \gls{lklr} at Exit from Degenerate Saddle Points]
\label{corr:lklrhandover_degenerate}
Let $\degsad$ be a \tha{p} degenerate saddle point ($p \ge 3$) with escape radius $r \le r_0$ (where $r_0$ satisfies the positivity conditions of Theorem~\ref{theorem:lplrhandover_degenerate}), let $a > 0$ and loss gap $\Delta L \triangleq \lossexp{\degsad} - \lossexp{\theta_{\min}}$ be as defined in Theorem~\ref{theorem:lplrhandover_degenerate}, and let $\kappa \in [1/2, 1)$ be the \gls{lklr} exponent. For the exit iterate $\theta_\tau$ to achieve a strict loss decrease $\lossexp{\theta_\tau} < \lossexp{\degsad}$ and satisfy the pointwise \gls{lklr} inequality $\norm{\lossgexp(\theta_\tau)} \ge \mu (\lossexp{\theta_\tau} - \lossexp{\theta_{\min}})^\kappa$, the escape radius $r$ must satisfy:
\begin{equation}
    r \ge \frac{\mu^{\frac{1}{p-1}} \Delta L^{\frac{\kappa}{p-1}}}{a^{\frac{1}{2(p-1)}}}.
    \label{eq:tighterboundonr1}
\end{equation}
Consequently, this handover is guaranteed provided the step-size-scaled noise variance satisfies:
\begin{equation}
    \eta \left(\frac{\rho_1}{\rho_2 + \rho_3} \right)^2 \ge \frac{2 K_p}{c'} \frac{\mu^{\frac{p}{p-1}} \Delta L^{\frac{\kappa p}{p-1}}}{a^{\frac{p}{2(p-1)}}}.
    \label{eq:tighterbound2}
\end{equation}
\end{corollary}

\begin{proof}
From the Taylor expansion and strict loss decrease ($\lossexp{\theta_\tau} < \lossexp{\degsad}$, so $\lossexp{\theta_\tau} - \lossexp{\theta_{\min}} < \Delta L$) in \Cref{sec:degenerate_saddle} and Theorem~\ref{theorem:lplrhandover_degenerate}, ensuring \cref{eq:lklr_condition} holds at exit requires
\begin{equation*}
    r^{p-1} a^{1/2} \ge \mu \Delta L^\kappa,
\end{equation*}
where $a$ is defined as in Theorem~\ref{theorem:lplrhandover_degenerate}. Rearranging this inequality yields \cref{eq:tighterboundonr1} directly. Furthermore, combining \cref{eq:tighterboundonr1} with the exit radius bound $r \le r_0 \le \left(\frac{\eta c' \rho_1^2}{2 K_p (\rho_2 + \rho_3)^2}\right)^{1/p}$ from \cref{eq:boundonr}, we obtain:
\begin{equation*}
    \left(\frac{\eta c' \rho_1^2}{2 K_p (\rho_2 + \rho_3)^2} \right)^{1/p} \ge \frac{\mu^{\frac{1}{p-1}} \Delta L^{\frac{\kappa}{p-1}}}{a^{\frac{1}{2(p-1)}}}.
\end{equation*}
Raising both sides to the power $p$ and rearranging yields \cref{eq:tighterbound2}, and invoking \Cref{asm:downstream} with $\lossexp{\theta_\tau} < \lossexp{\degsad}$ ensures handover into the local \gls{lklr} basin, completing the proof.
\end{proof}

\paragraph{Trade-off Between Escape Noise and Local Convergence Speed.}
\Cref{eq:tighterbound2} reveals a key structural trade-off between the escape phase and the \gls{lplr}/\gls{lklr} phase. As $\kappa$ increases from $1/2$ toward $1$, the exponent $\frac{\kappa p}{p-1}$ on $\Delta L$ in \cref{eq:tighterbound2} increases. In typical deep learning regimes where $\Delta L < 1$, a larger exponent strictly reduces the right-hand side of \cref{eq:tighterbound2}. Consequently, handing over to a fast \gls{lplr} ($\kappa = 1/2$) demands a strictly larger step-size-scaled noise variance $\eta \left(\frac{\rho_1}{\rho_2 + \rho_3}\right)^2$ to guarantee entry into the sharper linear convergence basin, whereas entering a wider \gls{lklr} ($\kappa > 1/2$) requires lower noise variance for initial handover at the cost of slower, sub-linear convergence rates thereafter.

\paragraph{On the Minimum Escape Radius $r$.}
\Cref{eq:tighterboundonr1} specifies the minimum distance $r$ that iterates must travel outward from a $p^{\text{th}}$-order degenerate saddle point before the local gradient becomes steep enough to enter a target \gls{lklr}. Because all derivatives up to order $p-1$ vanish at the saddle, the gradient norm grows only polynomially as $r^{p-1}$ along the escape direction; the fractional power $\frac{1}{p-1}$ captures this flattening penalty, showing that higher degeneracy $p$ requires escaping farther unless offset by strong $p^{\text{th}}$-order directional curvature $a$. 

At the same time, the numerator separates the geometric requirements of a \gls{pl} basin from those of a \gls{kl} basin: the exponent $\kappa$ dictates how far into the valley the iterate must reach (in deep learning scenarios $\Delta L < 1$). Reaching a fast, linear-convergence \gls{lplr} ($\kappa = 1/2$) requires a strictly larger handoff radius because the strong \gls{pl} condition holds only within a sharp, compact neighborhood deep inside the minimum's basin; by contrast, increasing $\kappa \in (1/2, 1)$ shrinks the required radius because the weaker \gls{kl} condition governs a wider, flatter \gls{lklr} that extends much closer to the saddle boundary.

\paragraph{A Note on Handover from Strict Saddle Points to \gls{lklr}.} 
For completeness, a parallel handover mechanism applies heuristically when escaping strict saddle points ($p=2$). Setting $p=2$ in \cref{eq:tighterboundonr1} suggests a minimum escape radius scaling of $r \propto \mu \Delta L^{\kappa}$ (with $\Delta L$ playing the role of $\Delta_{\text{sdl}}$). Analogously, handing over from a strict saddle to a \gls{lklr} ($\kappa \in [1/2, 1)$) informally suggests a step-size-scaled noise baseline of 
\begin{equation*}
    \eta \left(\frac{\rho_1}{\rho_2 + \rho_3}\right)^2 \ge \frac{2 K_2}{c'} \frac{\mu^2 \Delta L^{2\kappa}}{a},
\end{equation*}
which interpolates back to the \gls{pl} regime when $\kappa = 1/2$ (up to the factor of $2$ in the \gls{pl} convention). Regardless of whether escape originates from a strict ($p=2$) or degenerate ($p \ge 3$) saddle point, once the handover condition and \cref{asm:downstream} hold, the iterate $\theta_\tau$ enters a local region of attraction. This sets up our next agenda: characterizing the long-term stability and persistence of \gls{sgd} within this domain once handover occurs.

\section{No Slide-Backs (Once Inside \gls{lplr})}
\label{sec:ldt_Borkar_lplr}
Having established that the exit iterate $\theta_\tau$ is successfully inside a \gls{lplr}, we now formalize that there will be no slide-backs, that the \gls{sgd} trajectory is stable post handover.

\begin{theorem}[Exponential Retention in local \gls{pl} Basin]
\label{thm:exponential_retention_pl}
Let $\theta_\tau$ be the exit iterate at stopping time $\tau = \inf\{n \ge N \mid |Z_n| \ge r\}$ from a \tha{p} degenerate saddle point $\degsad$. Suppose $r$ satisfies \cref{eq:tighterboundonr1} so that $\theta_\tau \in \mathcal{D}_{\text{PL}}$, where $\mathcal{D}_{\text{PL}}$ denotes a local \gls{pl} basin of attraction with quasi-potential barrier
\begin{equation*}
    \Delta V_{\text{PL}} := \inf_{\theta \in \partial \mathcal{D}_{\text{PL}}} V(\theta_{\min}, \theta) > 0.
\end{equation*}
Let $\tau_{\text{exit}} = \inf\{n \ge \tau \mid \theta_n \notin \mathcal{D}_{\text{PL}}\}$ be the first exit time from $\mathcal{D}_{\text{PL}}$. Then, under constant step size $\eta > 0$, for any $\epsilon \in (0, \Delta V_{\text{PL}})$, the residence time within the basin satisfies:
\begin{equation}
    \lim_{\eta \to 0} \  \mathbb{P}\left( \tau_{\text{exit}} \ge \exp\left( \frac{\Delta V_{\text{PL}} - \epsilon}{\eta} \right) \;\Bigg|\; \theta_\tau \in \mathcal{D}_{\text{PL}} \right) = 1.
    \label{eq:exponential_retention}
\end{equation}
\end{theorem}

\begin{proof}[Sketch]
Applying the continuous-time large deviations framework of \cite{azizian2025global}, the diffusion limit of \gls{sgd} in the basin $\mathcal{D}_{\text{PL}}$ is governed by a Freidlin--Wentzell action functional. Since $\theta_{\min}$ is a stable attractor inside $\mathcal{D}_{\text{PL}}$, Theorem~4.1 of \cite{azizian2025global} directly yields the exponential lower bound \labelcref{eq:exponential_retention} on the exit time from the domain of attraction.
\end{proof}

\Cref{thm:exponential_retention_pl} highlights a separation of time scales in non-convex optimization near degenerate saddle points. While escaping the $p$-th order degenerate plateau $\mathcal{B}(\degsad, r)$ requires polynomial time in the step size, $\ex{\tau} = \mathcal{O}\left(\eta^{-2}(r^2 + K)\right)$, retention within the destination basin persists over an exponentially long horizon, $\Omega\left(\exp(\Delta V/\eta)\right)$. Crucially, while \Cref{thm:exponential_retention_pl} is stated for handover to a \gls{lplr} ($\mathcal{D}_{\text{PL}}$), the large deviations framework of \cite{azizian2025global} applies identically when handover occurs to a broader \gls{lklr} ($\mathcal{D}_{\text{KL}}$) with exponent $\kappa \in [1/2, 1)$, as the quasipotential barrier $\Delta V_{\text{KL}} > 0$ continues to dictate basin exit dynamics.

While complementary to the exponential quasipotential bounds of \Cref{thm:exponential_retention_pl}, the theory on the avoidance of traps by Borkar using the framework of stochastic approximation algorithms \cite{borkar2003avoidance, borkar2006erratum} provides an alternative, albeit weaker, high-probability framework for long-term stability without slide-back. Applying this framework requires a diminishing step-size sequence $\{\alpha_n\}_{n \ge 0}$ satisfying the classic Robbins--Monro conditions $\left(\sum \limits_{n \ge 0} \alpha_n = \infty, \sum \limits_{n \ge 0} \alpha_n^2 < \infty \right)$. Although our preceding escape and handover analyses assumed a constant step size $\eta$, analogous mechanics carry over to the Robbins--Monro regime provided the iterates encounter the degenerate saddle region early in the training trajectory. \textbf{\emph{In this regime, the remaining tail variance $\sum \limits_{n \ge N} \alpha_n^2$ must be sufficient to provide sufficient perturbation energy to drive $Z_n$ across the escape radius $r$, successfully handing over the iterate to a local \gls{pl} or \gls{kl} region.}} Once inside this domain of attraction, Borkar's Lock-in Theorem can be applied directly, ensuring that the process converges to $\theta_{\min}$ with high probability without returning to the saddle neighborhood. We formalize this mechanism below.

\begin{theorem}[Permanent Basin Lock-in via Preconditioned Rich Noise]
\label{thm:borkar_lockin}
Consider the \gls{sgd} iteration \cref{eq:graddescentstep} using a Robbins--Monro step-size sequence. Let $\tau = \inf\{n \ge N \mid |Z_n| \ge r\}$ be the stopping time at which the trajectory exits the $p^{\text{th}}$-order degenerate saddle neighborhood, say $\mathcal{B}(\degsad, r)$. If the preconditioned noise $\Upsilon_n$ satisfies the variance lower-bound
\begin{equation}
    \mathbb{E}\left[ \langle \Upsilon_n, \uu \rangle^2 \;\middle|\; \mathcal{F}_n \right] \ge \left( \frac{\rho_1}{\rho_2 + \rho_3} \right)^2 > 0,
    \label{eq:fim_rich_noise}
\end{equation}
and the exit radius $r$ satisfies a suitable modification of \cref{eq:tighterboundonr1}, then the exit boundary $\partial \mathcal{B}(\degsad, r)$ maps directly into the interior of a local attraction domain $\mathcal{D}_{\text{PL}}$ (or $\mathcal{D}_{\text{KL}}$). Further, the probability of permanent convergence to $\theta_{\min}$ without re-entry into the saddle neighborhood satisfies the lower bound:
\begin{equation}
    \mathbb{P}\left(\theta_n \to \theta_{\min} \;\middle|\; \theta_\tau \in \mathcal{D}_{\text{PL}} \right) \ge 1 - \mathcal{O}\left(b(\tau)\right),
    \label{eq:lockin_probability}
\end{equation}
where $b(\tau) = \sum_{m=\tau}^{\infty} \alpha_m^2$ represents the tail sum of the step sizes at exit time $\tau$.
\end{theorem}

\begin{proof}[Sketch]
Under the noise condition \cref{eq:fim_rich_noise}, the variance along the unstable direction drives the process $Z_n$ across the escape radius $r$ in polynomial time. Provided $r$ satisfies a suitable modification of \cref{eq:tighterboundonr1}, the exit iterate $\theta_\tau$ resides in the interior of $\mathcal{D}_{\text{PL}}$. Identifying the exit stopping time $\tau$ as Borkar's transition index $n_0$ and the local basin $\mathcal{D}_{\text{PL}}$ as the domain of attraction $B \subset W^c$, the lock-in probability lower bound \labelcref{eq:lockin_probability} follows directly from Theorem 3.1 of \cite{borkar2003avoidance}.
\end{proof}
\section{Experiments}
\label{sec:experiments}

Deterministic first- and second-order methods fail to escape degenerate saddle regions \cite{anandkumar2016efficient}. Although stochasticity from mini-batch sampling can empirically dislodge \gls{sgd} from such regions, it provides no theoretical guarantee of escape. To establish provable escape guarantees, \cref{eq:graddescentstep} explicitly injects gradient-modulated noise, amplifying perturbations in flat regions relative to regions of large gradient magnitude. While noise-induced escape from a degenerate saddle is itself expected, our theoretical analysis yields three stronger claims regarding the post-escape trajectory: (i) upon exiting the saddle region, the iterate immediately resides within a \gls{lplr} or \gls{lklr}; (ii) because the broader \gls{lklr} extends closer to the saddle than the narrower \gls{lplr}, entering it requires a lower noise level; and (iii) the iterate remains outside the saddle region without re-entry. We empirically validate these claims across two settings. In Experiment~1, we evaluate \cref{eq:graddescentstep} on a practical neural network; although the presence of a degenerate saddle cannot be formally certified, we initialize the iterate in a flat region to assess whether it escapes and subsequently satisfies a \gls{pl} inequality. In Experiment~2, we construct a synthetic objective with a known degenerate saddle and analytically characterized destination regions, enabling direct verification of each theoretical stage against its derived constants. Across both settings, standard \gls{sgd} serves as a baseline to isolate the necessity of explicit noise injection.

\subsection{Experimental setup}
\label{sec:exp_setup}

\paragraph{Experiment 1: Flat region on CIFAR-10.}
\label{sec:exp_cifar}
We train a compact GeLU-activated convolutional neural network on CIFAR-10 using cross-entropy loss. To ensure the objective is $\mathbb{C}^\infty$ as required by \Cref{A:activation}, the architecture omits both batch normalization and dropout. Weights are initialized near the origin ($0.1\times$ the default initialization), in the vicinity of the stationary point $\theta = 0$, where the network outputs a uniform class distribution, the loss equals $\ln 10$, and the gradient vanishes. Although we cannot formally certify that this point is a degenerate saddle, the surrounding landscape is flat, and no specialized initialization or warm-up is employed to bypass it. We evaluate standard \gls{sgd} and \cref{eq:graddescentstep} using identical constant step sizes and mini-batch sequences across five random seeds. Because the underlying landscape constants are unknown for a practical neural network, $\rho_1$ and $\rho_2$ are treated as standard hyperparameters. To monitor the local geometry along the trajectory, we record
\begin{equation}
\label{eq:PLconstant_estimate}
R_{\mathrm{PL}}(\theta_n) \triangleq \frac{\norm{\lossgexp(\theta_n)}^2}{2\left(\lossexp{\theta_n} - \mathbb{L}^*\right)}, \qquad \mathbb{L}^* = 0,
\end{equation}
which provides a lower bound on the \gls{pl} ratio relative to the true minimum.
The architecture, hyperparameters and evaluation protocol are given in \Cref{sec:appendix_exp1}.
\paragraph{Experiment 2: Fourth-order degenerate saddle with known constants.}
\label{sec:exp_synthetic}
We consider a synthetic two-output linear model $f_{a,b}(x) = (a^4 x,\; b x)$---combining a weight-tied four-layer branch in $a$ with a single-layer branch in $b$---with inputs $x \in \{-1, +1\}$ and targets $y = (x, 0)$. Under the per-sample loss $\ell_q(\hat{y}, y) = 0.1\big[(\hat{y}_1 - y_1)^q + (\hat{y}_2 - y_2)^2\big]$ for $q \in \{2, 4\}$, using $x^2 = x^4 = 1$ yields the expected loss
\begin{equation}
    \mathbb{L}_q(a,b) = 0.1\left[(a^4 - 1)^q + b^2\right], \qquad q \in \{2, 4\}.
    \label{eq:exp_toy_loss}
\end{equation}
The origin $\degsad = (0,0)$ is a fourth-order ($p = 4$) degenerate saddle whose Hessian vanishes along the escape direction $e_a$. The global minima $(\pm 1, 0)$ lie in a \gls{lplr} for $q = 2$ and a \gls{lklr} ($\kappa = 3/4$) for $q = 4$. Because every sample incurs the same loss, mini-batch noise vanishes ($M_{n+1} \equiv 0$), reducing \gls{sgd} to gradient descent so that only the injected noise $\Upsilon_n$ can drive escape. All constants ($r$, $\rho_1$, $\rho_2$, $\mu$) are computed \emph{a priori}; the noise is set by \cref{eq:degenerate_radius_bound} at the escape radius $r$ and exceeds the handoff thresholds of \cref{eq:thmboundonvariance} and \cref{eq:tighterbound2} ($0.150 \ge 0.137$ for \gls{pl}, $0.124 \ge 0.112$ for \gls{kl}). Analytic lower bounds $\psi(\theta) \le R(\theta)$ certify the \gls{pl} and \gls{kl} destination regions:
\[
\mathcal{D}_{\mathrm{PL}} = \set{\abs{a} \ge 0.374}, \qquad \mathcal{D}_{\mathrm{KL}} = \set{\abs{a} \ge 0.317,\ \abs{b} \le 15.5}.
\]
We run $200$ trajectories of $50{,}000$ iterations per configuration, initialized at or near the saddle, under constant and Robbins--Monro step sizes. To isolate gradient-dependent scaling, we include an isotropic Gaussian noise control matched to the zero-gradient variance of $\Upsilon_n$.
The constants, step sizes, random seeds and the derivation of the certified regions are given in \Cref{sec:appendix_exp2}.
\subsection{Results}
\label{sec:exp_results}

\begin{figure}[h]
    \centering
        \includegraphics[width=0.42\textwidth]{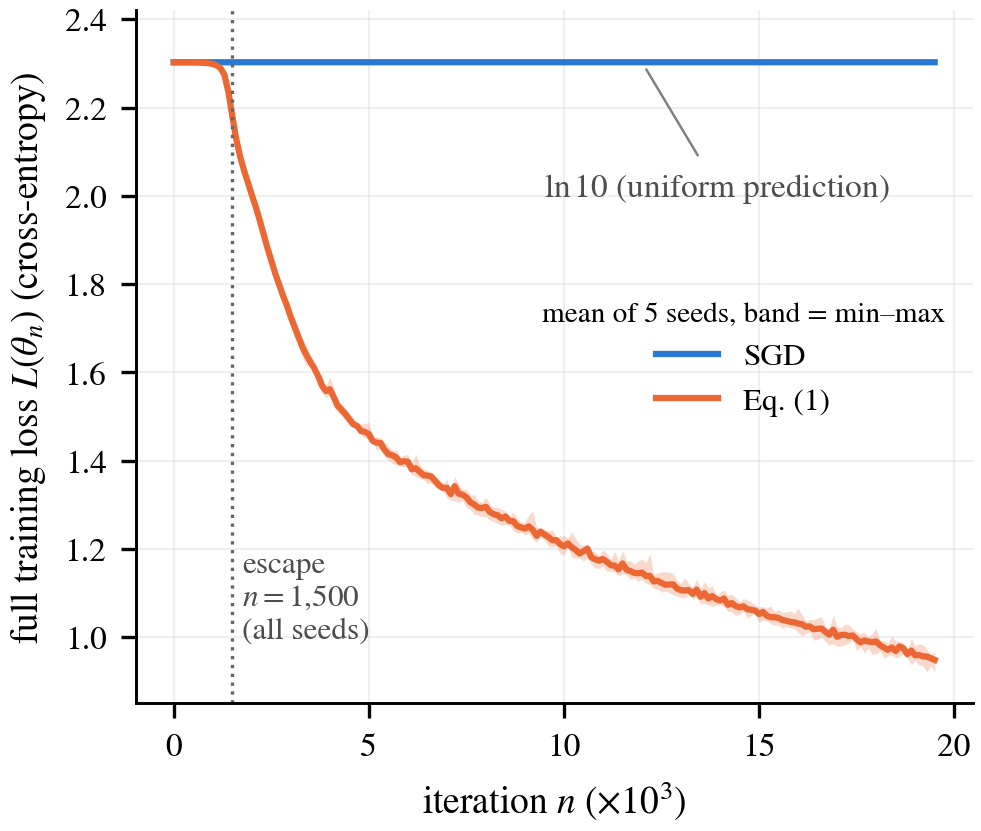}\hfill
    \includegraphics[width=0.42\textwidth]{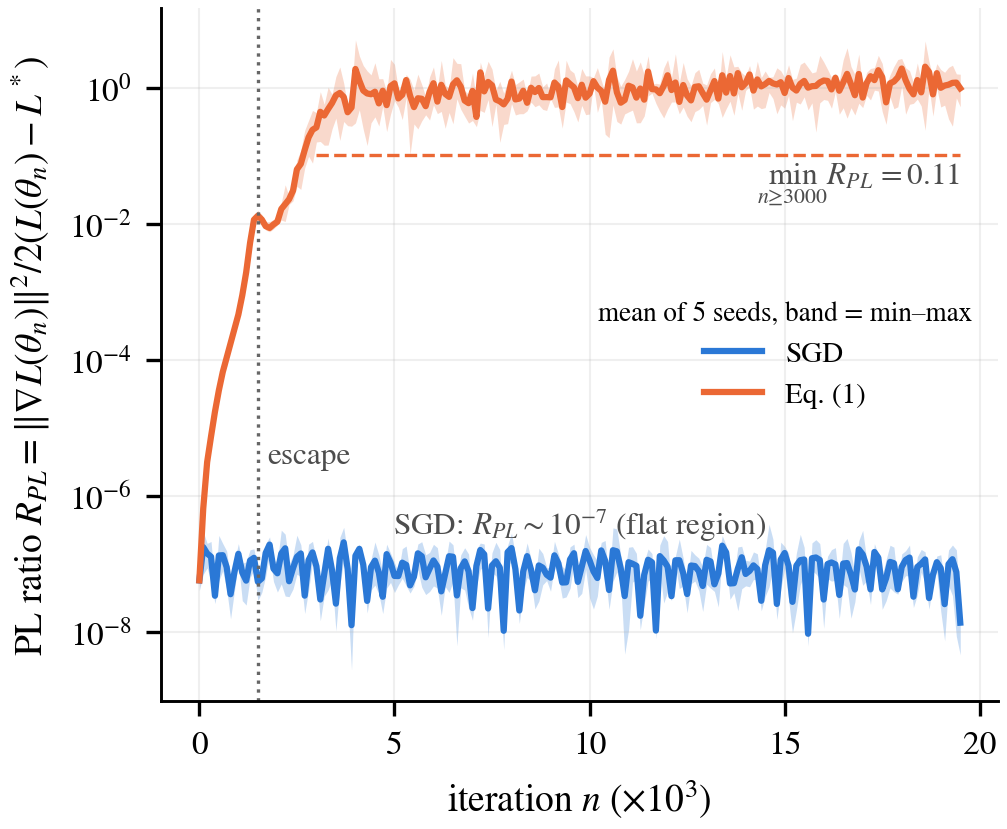}\\[2mm]
    \includegraphics[width=0.42\textwidth]{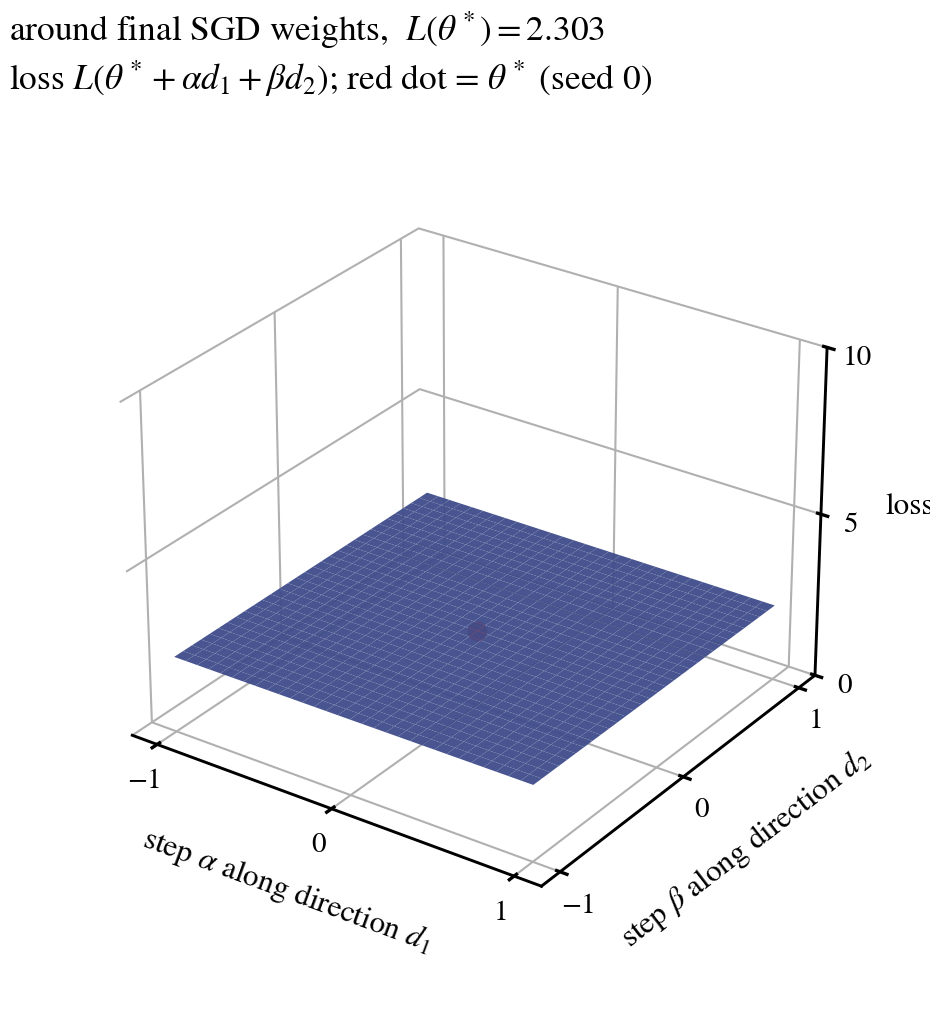}\hfill
    \includegraphics[width=0.42\textwidth]{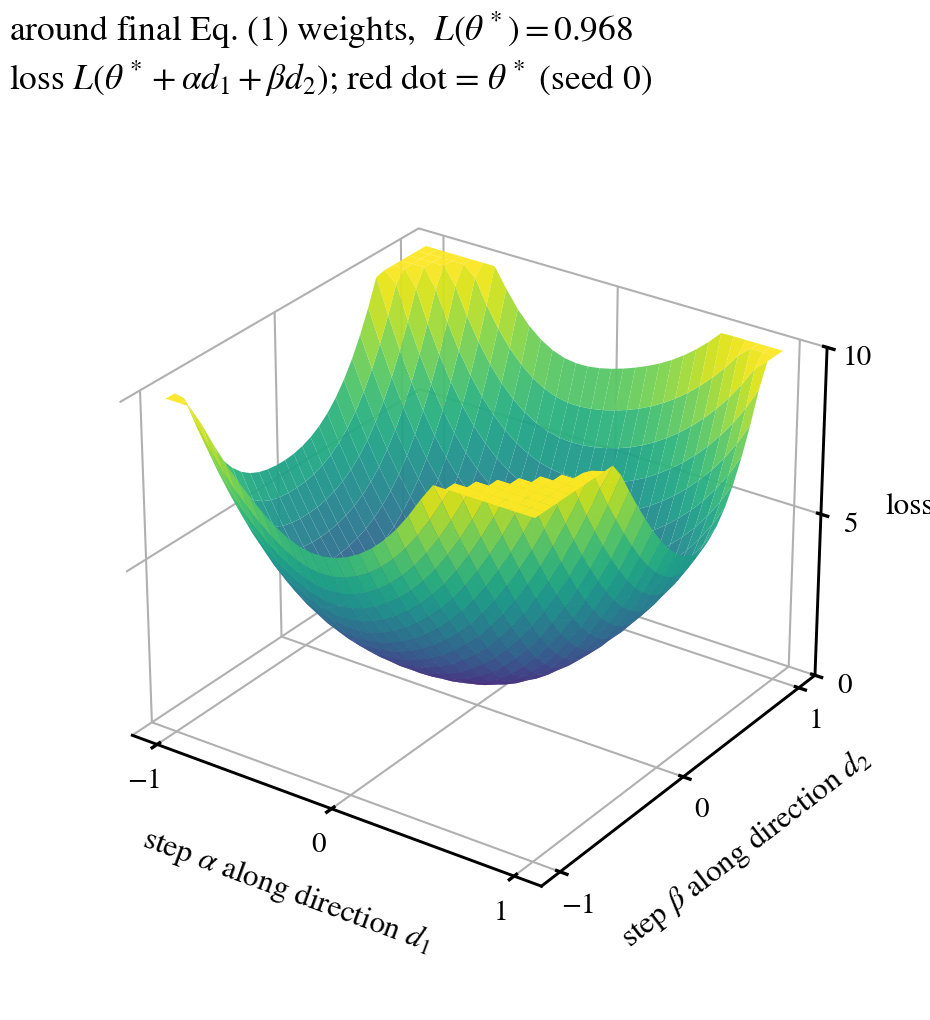}
    \caption{Experiment~1, CIFAR-10 (mean over 5 seeds, band = min--max).
    (a) Full training loss vs.\ iteration: \gls{sgd} (blue) stays at $\ln 10$; \cref{eq:graddescentstep} (orange) escapes at $n = 1{,}500$ (dotted line) on every seed.
    (b) \gls{pl} ratio $R_{\mathrm{PL}}$ (\cref{eq:PLconstant_estimate}) vs.\ iteration, log scale: $\approx 10^{-7}$ along \gls{sgd}; at least $0.1$ along \cref{eq:graddescentstep} from $n = 3{,}000$ (dashed line).
    (c,d) Loss $\mathbb{L}(\theta^* + \alpha d_1 + \beta d_2)$ around the final weights $\theta^*$ (red dot) along two random filter-normalised directions $d_1, d_2$ (seed 0): flat for \gls{sgd}, a curved basin for \cref{eq:graddescentstep}.}
    \label{fig:exp_cifar}
\end{figure}

\paragraph{Experiment 1.}
Vanilla \gls{sgd} remains trapped in the flat region across all seeds, with its loss fixed at $\ln 10$ throughout training, confirming that mini-batch noise alone is insufficient (\Cref{fig:exp_cifar}(a)). In contrast, \cref{eq:graddescentstep} escapes after $1{,}500$ iterations on every seed and continues decreasing the loss for the remainder of training.

Along the standard \gls{sgd} trajectories, the \gls{pl}-constant estimate $R_{\mathrm{PL}}$ (\cref{eq:PLconstant_estimate}) remains near $10^{-7}$, reflecting a vanishing gradient at a non-zero loss. In contrast, once noise-modulated \gls{sgd} (\cref{eq:graddescentstep}) escapes the flat region, $R_{\mathrm{PL}}$ increases by roughly seven orders of magnitude and remains at least $0.1$ for all $n \ge 3{,}000$, confirming that the iterates enter a region satisfying a \gls{pl} inequality (\Cref{fig:exp_cifar}(b)). Loss landscape slices around the final weights corroborate this contrast, revealing a flat plateau for standard \gls{sgd} versus a curved basin for noise-modulated \gls{sgd} (\Cref{fig:exp_cifar}(c,d)).

\paragraph{Experiment 2.}
Standard \gls{sgd} remains trapped at the saddle, where both the gradient and mini-batch noise vanish; even when initialized nearby, gradient descent requires hundreds of thousands of iterations to escape. In contrast, noise-modulated \gls{sgd} (\cref{eq:graddescentstep}) escapes in every trajectory, doing so roughly an order of magnitude faster than the upper bound predicted by \Cref{theorem:degenerate_poly_escape} (\Cref{tab:exp_toy}).

\begin{table}[H]
\centering
\caption{Escape and handover in Experiment~2 (200 trajectories per row; \cref{eq:graddescentstep} with constant step). \Gls{sgd} escapes in $0\%$ of trajectories in every configuration.}
\label{tab:exp_toy}
\begin{tabular}{@{}llcccccc@{}}
\toprule
Destination & Start & Escaped & $\mathbb{E}[\tau]$ & Bound (\Cref{theorem:degenerate_poly_escape}) & median $\tau_h$ & median $\tau$ & $\theta_\tau \in \mathcal{D}$ \\
\midrule
\gls{lplr} ($q=2$) & saddle & 100\% & 35.9 & 331 & 19   & 24   & 100\% \\
\gls{lplr} ($q=2$) & near   & 100\% & 35.0 & 331 & 22   & 26   & 100\% \\
\gls{lklr} ($q=4$) & saddle & 100\% & 27.5 & 269 & 17   & 21   & 100\% \\
\gls{lklr} ($q=4$) & near   & 100\% & 25.3 & 269 & 17.5 & 19.5 & 100\% \\
\bottomrule
\end{tabular}
\end{table}

\begin{figure}[h]
    \centering
        \includegraphics[width=0.32\textwidth]{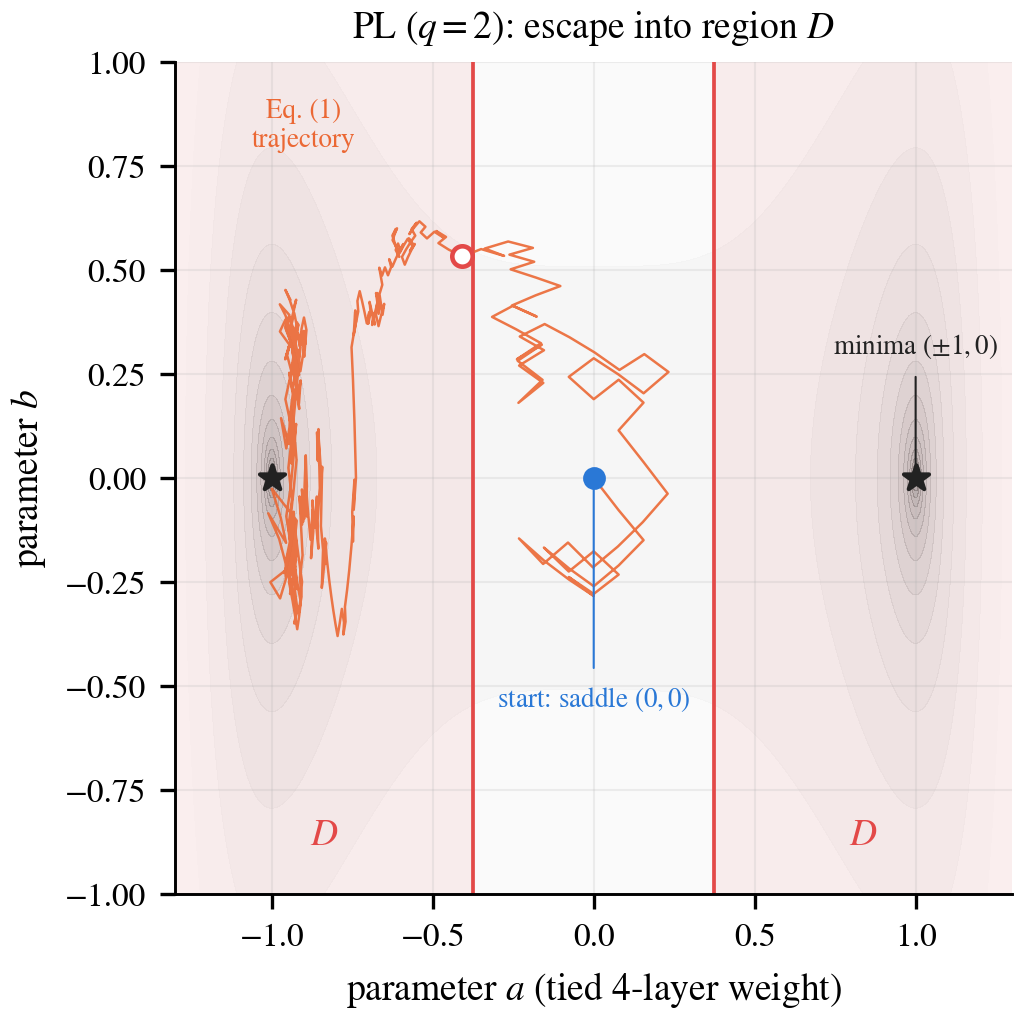}\hfill
    \includegraphics[width=0.32\textwidth]{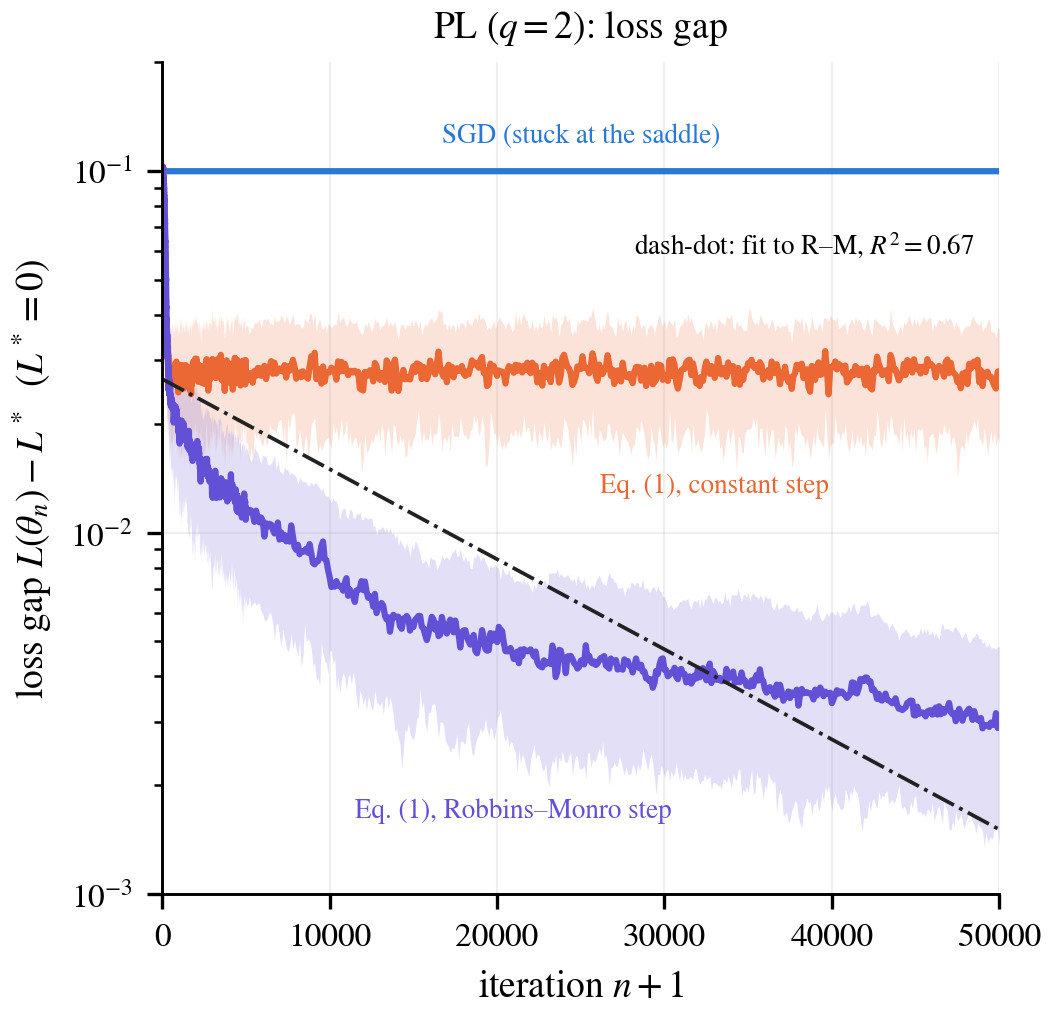}\hfill
    \includegraphics[width=0.32\textwidth]{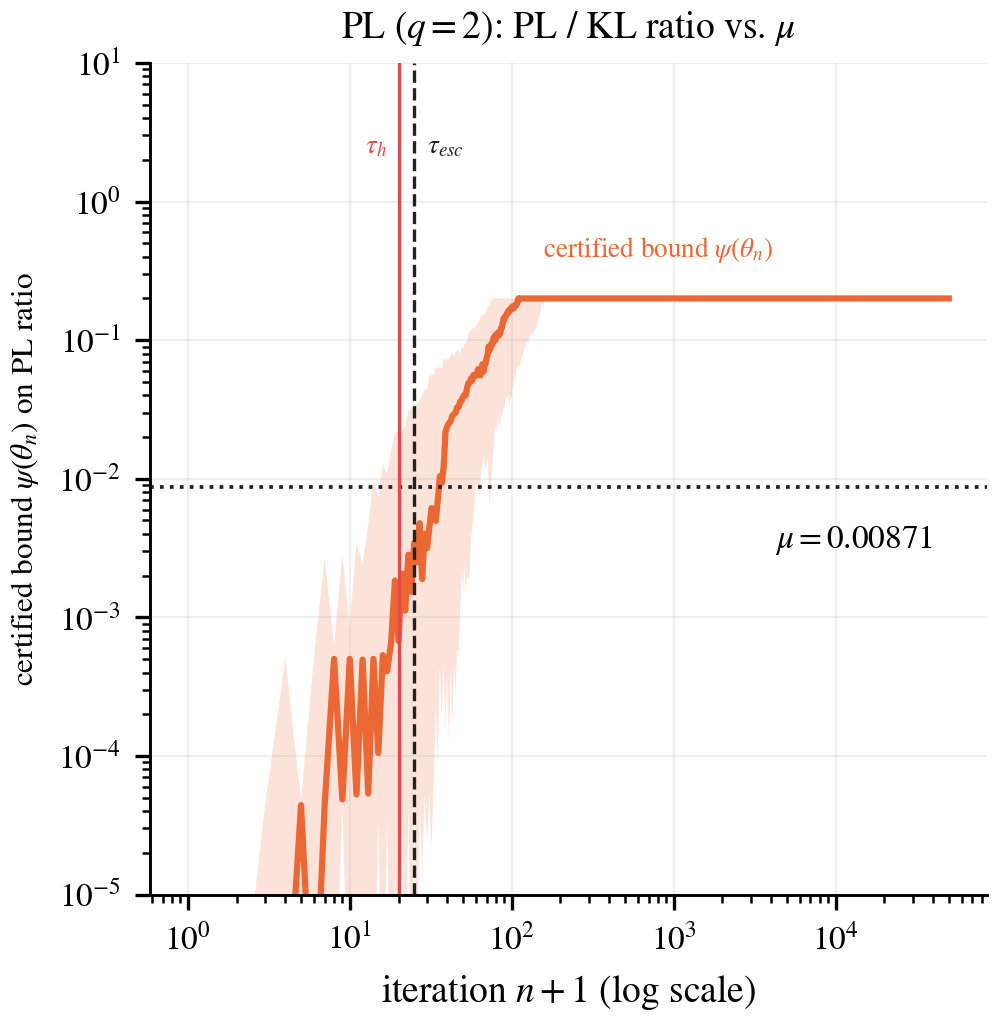}\\[2mm]
    \includegraphics[width=0.32\textwidth]{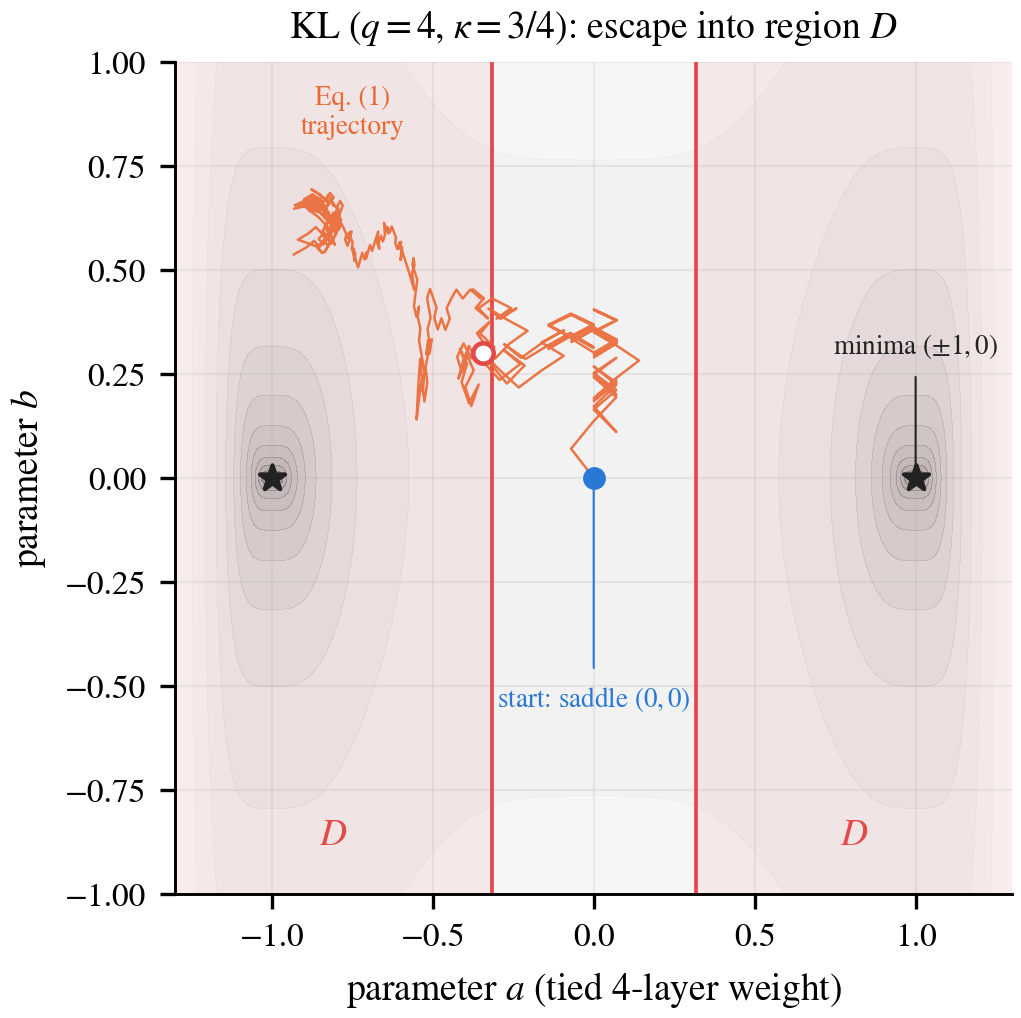}\hfill
    \includegraphics[width=0.32\textwidth]{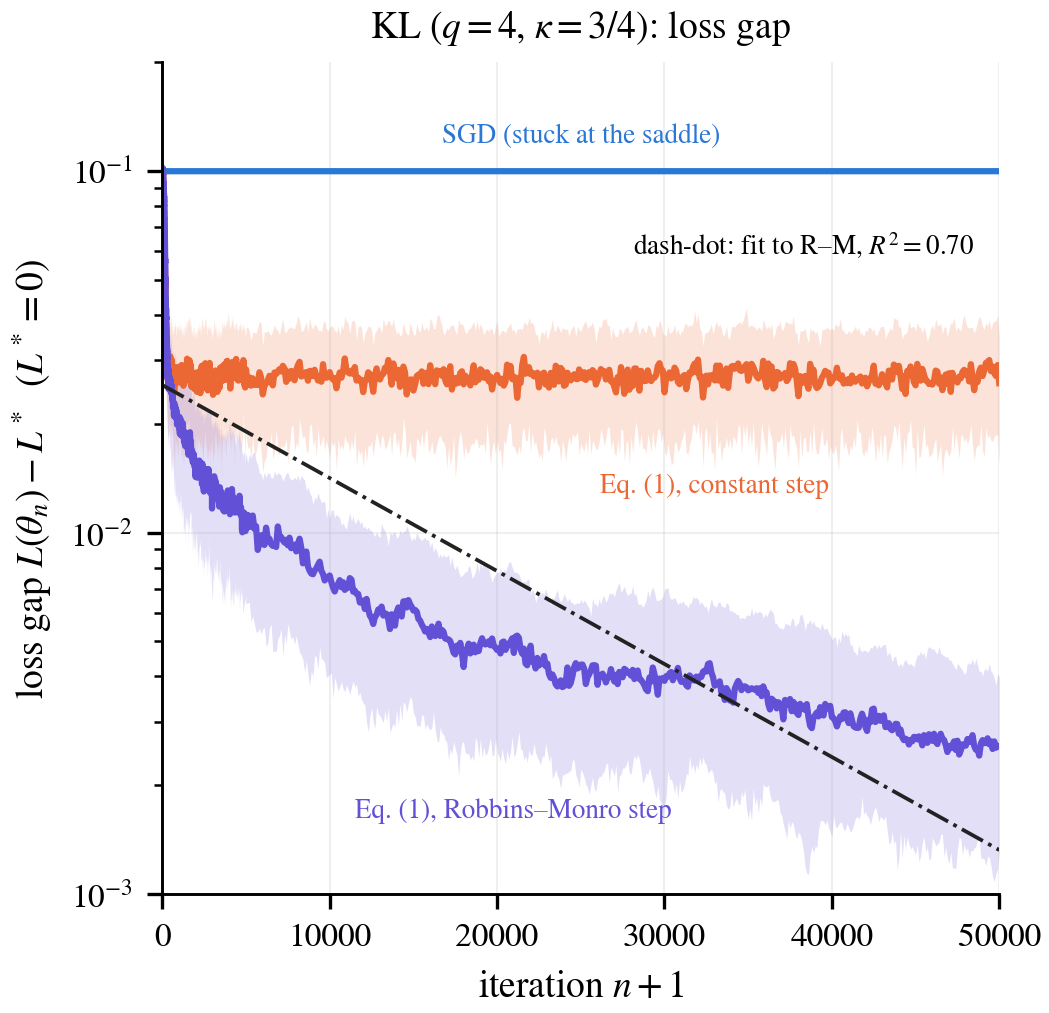}\hfill
    \includegraphics[width=0.32\textwidth]{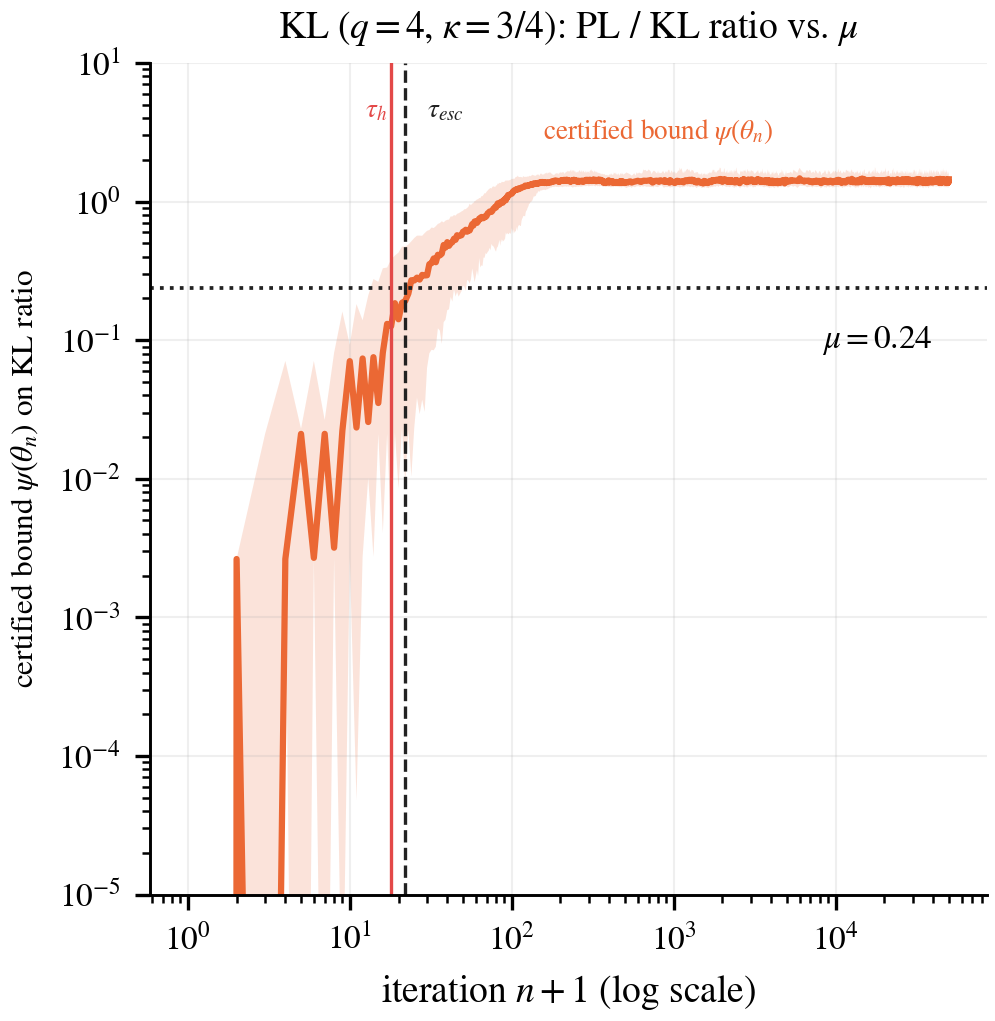}
    \caption{Experiment~2, fourth-order degenerate saddle; top row \gls{lplr} ($q = 2$), bottom row \gls{lklr} ($q = 4$, $\kappa = 3/4$). Curves are medians over 200 trajectories started at the saddle; bands are interquartile ranges.
    (a,d) Parameter plane $(a, b)$ over the loss contours: the blue dot is the saddle $(0, 0)$, where every run starts; the black stars are the minima $(\pm 1, 0)$; the red vertical lines bound the certified region $\mathcal{D}$ (shaded red); the orange path is one trajectory of \cref{eq:graddescentstep} and the open red circle marks its handover into $\mathcal{D}$.
    (b,e) Loss gap $\mathbb{L}(\theta_n) - \mathbb{L}^*$ vs.\ iteration: \gls{sgd} (blue) stays at the saddle value $0.1$; \cref{eq:graddescentstep} with a constant step (orange) escapes and levels off at a noise floor; \cref{eq:graddescentstep} with the Robbins--Monro step (purple) keeps decreasing; the dash-dotted line is a log-linear fit to the Robbins--Monro median.
    (c,f) Certified lower bound $\psi(\theta_n)$ on the \gls{pl}/\gls{kl} ratio for \cref{eq:graddescentstep} with a constant step, vs.\ iteration (log scale): it crosses $\mu$ (dotted horizontal line) at the median handover time $\tau_h$ (solid red vertical line), just before the median escape time $\tau_{esc}$ (dashed vertical line), and stays above $\mu$.}
    % TODO: if (b,e) are re-plotted as log loss gap against a linear iteration axis, state the axes here.
    \label{fig:exp_toy}
\end{figure}

The handoff radii prescribed by \Cref{theorem:lplrhandover_degenerate} and \Cref{corr:lklrhandover_degenerate} ($0.411$ for \gls{pl}, $0.329$ for \gls{kl}) lie strictly beyond the boundaries of the certified regions ($0.374$, $0.317$) and within the escape radius ($0.420$, $0.337$), ensuring that every exit iterate is already inside its destination region. In fact, iterates enter the certified region prior to crossing the escape radius (median handover time $\tau_h < \tau$, \Cref{tab:exp_toy}), confirming that no gap separates escape from handover; correspondingly, the certified ratio crosses $\mu$ at handover and remains above it thereafter (\Cref{fig:exp_toy}(c,f)). Consistent with \Cref{sec:lklrhandover}, the \gls{lklr} extends closer to the saddle than the \gls{lplr} ($\abs{a} \ge 0.317$ versus $0.374$) and requires less noise to enter ($0.124$ versus $0.150$), resulting in faster escape (\Cref{tab:exp_toy}). Theory predicts that this faster entry comes at the cost of a slower, sub-linear convergence rate after handover; because the two destination regions arise from distinct loss functions, this comparison illustrates the trade-off rather than isolating it.

Once inside the destination region, iterates do not return to the saddle. Although several trajectories briefly re-cross the certified boundary immediately after handover, none returns to and remains in the saddle region; within at most a few hundred iterations, every trajectory stays locked inside the destination region for the remainder of the $50{,}000$-iteration run, matching the exponentially long retention guarantees of \Cref{thm:exponential_retention_pl,thm:borkar_lockin}. Following handover, the loss decreases steadily under a Robbins--Monro step-size schedule and levels off near the minimum under a constant step size (\Cref{fig:exp_toy}(b,e)).

The isotropic control confirms that this post-escape stability depends on gradient-dependent noise scaling. Although isotropic noise escapes equally fast, it fails to settle: under a constant step size, iterates repeatedly exit the certified region throughout the run, and the resulting loss plateau is $6$--$8\times$ higher. This contrast stems directly from the design of $\Upsilon_n$, which injects large perturbations on the flat saddle plateau where the gradient vanishes, while attenuating them along the steeper slopes of the basin.
% TODO: once Figure 2(b,e) is re-plotted as log loss gap vs. linear iteration axis, state here what it shows (straight line in the LPLR, bending curve in the LKLR).

\subsection{Key empirical takeaways}
\label{sec:exp_conclusions}
The experiments support each step of the chain established in \Cref{sec:degenerate_saddle,sec:ldt_Borkar_lplr}. Where the gradient vanishes, plain \gls{sgd} does not leave the flat region in either experiment, even on CIFAR-10 where mini-batch noise is present, so the noise has to be injected explicitly. With it, \cref{eq:graddescentstep} escapes in every run, well within the bound of \Cref{theorem:degenerate_poly_escape}, and at the moment of escape the iterate is already in a \gls{pl}/\gls{kl} region: inside the certified region in Experiment~2, and satisfying a \gls{pl} inequality on CIFAR-10. Consistent with the theory, the broad \gls{lklr} begins closer to the saddle than the narrow \gls{lplr} and requires less noise to enter.

Once inside, the iterates do not slide back into the saddle region, whereas isotropic noise of the same size keeps leaving the certified region; scaling the noise to the flatness of the landscape is what lets the iterates settle. They then converge towards the minimum. Nothing in Experiment~1 is tailored to the method: the initialization is not chosen to avoid the flat region, and $\rho_1, \rho_2$ are set like any other hyperparameter. We therefore expect the same behavior in other settings in which training starts in a flat region.
\section{Conclusion}
\label{sec:conclusion}

In this paper, we presented a full analysis for optimizing deep neural network loss landscapes using stochastic gradient descent augmented with FIM-scaled anisotropic noise. We established expected polynomial-time escape bounds from both strict ($p=2$) and degenerate saddle points ($p \ge 3$). Once escaped, we showed that the iterates enter a \gls{lplr} or \gls{lklr}. We explicitly calculated the handoff radius $r$, at which the iterate has escaped the saddle region and entered a local mimimum basin. The following are the key observations from our analyses:
\begin{enumerate}
    \item\textbf{Strict Saddle Escape Radius:} For strict saddle points, the non-vanishing negative curvature (minimum eigenvalue $\abs{\mumin} > 0$, i.e., $\mu_{\min} < 0$) induces an upper bound on the escape radius $r \le \frac{\kappa \abs{\mumin}}{L_2}$, guaranteeing a strict loss decrease $\lossexp{\theta_\tau} < \lossexp{\saddle}$ and handover to a \gls{lplr} provided the suboptimality gap satisfies $\Delta_{\text{sdl}} \le \frac{\kappa^2 \abs{\mumin}^4}{2 \mu L_2^2}$.

\textbf{Degenerate Saddle Escape Radius:} For $p^{\text{th}}$-order degenerate saddles ($p \ge 3$), the escape radius is lower-bounded as a polynomial function of the landscape flatness:
\[
    r \ge \left(\frac{2\mu \Delta L}{a}\right)^{\frac{1}{2(p-1)}}
\]
to guarantee a strict loss decrease $\lossexp{\theta_\tau} < \lossexp{\degsad}$ and handover to a fast \gls{lplr}. Handover to a sub-linear \gls{lklr} ($\kappa \in (1/2, 1)$) requires
\[
    r \ge \frac{\mu^{\frac{1}{p-1}} \Delta L^{\frac{\kappa}{p-1}}}{a^{\frac{1}{2(p-1)}}},
\]
where $\kappa = 1/2$ recovers the \gls{lplr} regime up to the factor of $2$ in the $2\mu_{\text{PL}}$ \gls{pl} convention (with $\mu_{\text{PL}} = \mu^2/2$). In typical deep learning scenarios where $\Delta L < 1$, the condition $\kappa > 1/2$ implies $\Delta L^{\frac{\kappa}{p-1}} < \Delta L^{\frac{1}{2(p-1)}}$. Thus, reaching a fast \gls{lplr} requires escaping to a strictly \emph{larger} handoff radius than reaching an \gls{lklr} because the stronger \gls{pl} condition enforces a sharp, compact basin deep around the local minimum—iterates must travel farther outward from the flat saddle region to enter it—whereas the weaker \gls{kl} condition accommodates wider, flatter basins that extend closer to the saddle boundary.
\item \textbf{Convergence Trade-offs:} Entering a fast linear \gls{lplr} requires a higher step-size-scaled noise threshold,
\[
    \eta \left(\frac{\rho_1}{\rho_2 + \rho_3}\right)^2 \ge \frac{2K_p}{c'}\left(\frac{2\mu \Delta L}{a}\right)^{\frac{p}{2(p-1)}},
\]
whereas settling for a sub-linear \gls{lklr} ($\kappa \in (1/2, 1)$) relaxes this requirement to
\[
    \eta \left(\frac{\rho_1}{\rho_2 + \rho_3}\right)^2 \ge \frac{2 K_p}{c'} \frac{\mu^{\frac{p}{p-1}} \Delta L^{\frac{\kappa p}{p-1}}}{a^{\frac{p}{2(p-1)}}}.
\]
When $\Delta L < 1$, increasing $\kappa$ above $1/2$ raises the exponent $\frac{\kappa p}{p-1}$ and strictly reduces the right-hand side. Consequently, reaching a steep \gls{lplr} basin demands a larger step-size-scaled noise level than entering a wider \gls{lklr}, which lowers the escape noise barrier at the cost of slower, sub-linear convergence thereafter.
\end{enumerate}

Escaping to a \gls{lplr} requires both a higher step-size-scaled noise and a larger handoff radius than escaping to a \gls{lklr}.
Finally, we leverage Freidlin-Wentzell large deviation theory via \cite{azizian2025global} and Borkar's lock-in framework, to show that post-handover the iterates remain locked inside the local minimum basin with high probability, preventing trajectory slide-backs.


\newpage

\appendix
\section{Auxilliary Lemma} \label{sec:appendix}
\begin{lemma}[Interchange of Expectation and Differentiation]
Let $\ell(\theta, \xi)$ be $\mathbb{C}^\infty$ in $\theta \in \mathbb{R}^d$ for $\mathcal{P}$-almost every $\xi \sim \mathcal{P}(\mathcal{D})$. Assume that for every $\theta \in \mathbb{R}^d$:
\begin{enumerate}
    \item[a)] There exists an open neighborhood $U_\theta \subseteq \mathbb{R}^d$ of $\theta$ such that $\ell(\theta', \cdot) \in L^1(\mathcal{P})$ for all $\theta' \in U_\theta$, i.e., $\mathbb{L}(\theta') \triangleq \mathbb{E}_{\xi \sim \mathcal{P}(\mathcal{D})} \left[\ell(\theta', \xi)\right]$ is well-defined and finite on $U_\theta$.
    \item[b)] There exist a radius $r_\theta > 0$ (with $B(\theta, r_\theta) \subseteq U_\theta$) and a constant $L_\theta > 0$, both independent of $\xi$, such that $\nabla_\theta \ell(\cdot, \xi)$ is $L_\theta$-Lipschitz continuous on the open ball $B(\theta, r_\theta)$ for $\mathcal{P}$-almost every $\xi$:
    \begin{equation}
        \|\nabla_\theta \ell(\theta_1, \xi) - \nabla_\theta \ell(\theta_2, \xi)\| \le L_\theta \|\theta_1 - \theta_2\|, \quad \forall \theta_1, \theta_2 \in B(\theta, r_\theta).
    \end{equation}
\end{enumerate}
Then $\mathbb{L}(\theta)$ is continuously differentiable, $\nabla_\theta \mathbb{L}(\theta)$ is locally Lipschitz continuous, and the gradient and expectation operators commute:
\begin{equation}
    \nabla_\theta \mathbb{L}(\theta) = \nabla_\theta \mathbb{E}_{\xi \sim \mathcal{P}(\mathcal{D})} \left[ \ell(\theta, \xi) \right] = \mathbb{E}_{\xi \sim \mathcal{P}(\mathcal{D})} \left[ \nabla_\theta \ell(\theta, \xi) \right].
\end{equation}
\end{lemma}

\begin{proof}
Fix an arbitrary $\theta \in \mathbb{R}^d$, and let $r_\theta > 0$ and $L_\theta > 0$ be the uniform radius and Lipschitz constant from \cref{A:Lipschitz}.

First, we settle the question of integrability of $\|\nabla_\theta \ell(\theta, \xi)\|$.
Fix $\delta \in (0, r_\theta)$. For each standard basis vector $e_i \in \mathbb{R}^d$ ($i = 1, \dots, d$), the line segment $\{\theta + s e_i : s \in [0, \delta]\}$ lies inside $B(\theta, r_\theta)$. Since $\ell(\cdot, \xi) \in C^\infty$ in the $\theta$ coordinate, the Fundamental Theorem of Calculus yields
\begin{equation}
    \ell(\theta + \delta e_i, \xi) - \ell(\theta, \xi) - \delta \frac{\partial \ell (\theta, \xi)}{\partial \theta_i}
    = \int_0^\delta \left( \frac{ \partial  \ell(\theta + s e_i, \xi) }{\partial \theta_i} - \frac{\partial \ell (\theta, \xi)}{\partial \theta_i} \right) ds.
\end{equation}
Applying \cref{A:Lipschitz} gives $\left| \frac{\partial \ell (\theta + s e_i, \xi)}{\partial \theta_i} - \frac{\partial \ell (\theta, \xi)}{\partial \theta_i} \right| \le \|\nabla_\theta \ell(\theta + s e_i, \xi) - \nabla_\theta \ell(\theta, \xi)\| \le L_\theta s$, so
\begin{equation}
    \left| \ell(\theta + \delta e_i, \xi) - \ell(\theta, \xi) - \delta \frac{\partial \ell (\theta, \xi)}{\partial \theta_i} \right| \le \int_0^\delta L_\theta s \, ds = \frac{1}{2} L_\theta \delta^2.
\end{equation}
By the reverse triangle inequality,
\begin{equation}
    \delta \left| \frac{\partial \ell (\theta, \xi)}{\partial \theta_i} \right| \le |\ell(\theta + \delta e_i, \xi)| + |\ell(\theta, \xi)| + \frac{1}{2} L_\theta \delta^2.
\end{equation}
Taking expectations and using \cref{A:activation}, we obtain $\mathbb{E}_\xi \left[ \left| \frac{\partial \ell (\theta, \xi)}{\partial \theta_i} \right| \right] < \infty$ for every $i = 1, \dots, d$. Since $\|\nabla_\theta \ell(\theta, \xi)\| \le \sum_{i=1}^d \left| \frac{\partial \ell (\theta, \xi)}{\partial \theta_i} \right|$, it follows that
\begin{equation}
    \mathbb{E}_\xi \left[ \|\nabla_\theta \ell(\theta, \xi)\| \right] < \infty.
\end{equation}

Next, we show that the expectation and derivative can be interchanged along arbitrary directions.
Let $v \in \mathbb{R}^d$ be an arbitrary direction. If $v = 0$, the directional derivative is trivially $0 = \langle \mathbb{E}_\xi[\nabla_\theta \ell(\theta, \xi)], 0 \rangle$. Assume $v \neq 0$, and let $\{h_n\}_{n=1}^\infty \subset \mathbb{R} \setminus \{0\}$ be any sequence with $\lim \limits_{n \to \infty} h_n = 0$. Choose $h_0 > 0$ such that $h_0 \|v\| < r_\theta$. For all sufficiently large $n$, $|h_n| \le h_0$, ensuring that $\theta + t h_n v \in B(\theta, r_\theta)$ for all $t \in [0, 1]$. Define the difference quotients
\begin{equation}
    g_n(\xi) \triangleq \frac{\ell(\theta + h_n v, \xi) - \ell(\theta, \xi)}{h_n}.
\end{equation}
We immediately get pointwise convergence because $\ell(\cdot, \xi) \in \mathbb{C}^\infty$ -
    $\lim_{n \to \infty} g_n(\xi) = \langle \nabla_\theta \ell(\theta, \xi), v \rangle \ a.s.$
    By the Mean Value Theorem, for each $n$ there exists $t_n \in (0, 1)$ such that
    \begin{equation}
        |g_n(\xi)| = |\langle \nabla_\theta \ell(\theta + t_n h_n v, \xi), v \rangle| \le \|\nabla_\theta \ell(\theta + t_n h_n v, \xi)\| \|v\|.
    \end{equation}
    Using \cref{A:Lipschitz} on $B(\theta, r_\theta)$, for all $n$ with $|h_n| \le h_0$ we have
    \begin{equation}
        \|\nabla_\theta \ell(\theta + t_n h_n v, \xi)\| \le \|\nabla_\theta \ell(\theta, \xi)\| + L_\theta t_n |h_n| \|v\| \le \|\nabla_\theta \ell(\theta, \xi)\| + L_\theta h_0 \|v\|.
    \end{equation}
    Hence $|g_n(\xi)| \le Y(\xi)$ a.s., where
    $
        Y(\xi) \triangleq \Big( \|\nabla_\theta \ell(\theta, \xi)\| + L_\theta h_0 \|v\| \Big) \|v\|;
    $
    and $\mathbb{E}_\xi[Y(\xi)] = \|v\| \, \mathbb{E}_\xi[\|\nabla_\theta \ell(\theta, \xi)\|] + L_\theta h_0 \|v\|^2 < \infty$.

Applying Lebesgue's Dominated Convergence Theorem yields
\begin{align}
    \lim_{n \to \infty} \frac{\mathbb{L}(\theta + h_n v) - \mathbb{L}(\theta)}{h_n}
    &= \lim_{n \to \infty} \mathbb{E}_\xi \left[ g_n(\xi) \right]
     = \mathbb{E}_\xi \left[ \lim_{n \to \infty} g_n(\xi) \right] \nonumber \\
    &= \mathbb{E}_\xi \left[ \langle \nabla_\theta \ell(\theta, \xi), v \rangle \right]
     = \left\langle \mathbb{E}_\xi \left[ \nabla_\theta \ell(\theta, \xi) \right], v \right\rangle.
\end{align}
Since the sequence $h_n \to 0$ was arbitrary, the directional derivative $D_v \mathbb{L}(\theta)$ exists for every $v \in \mathbb{R}^d$ and equals $\left\langle \mathbb{E}_\xi \left[ \nabla_\theta \ell(\theta, \xi) \right], v \right\rangle$.

To complete the proof, we observe that
setting $v = e_i$ ($i = 1, \dots, d$) shows that all partial derivatives $\frac{\partial \mathbb{L}(\theta)}{\partial \theta_i} = \mathbb{E}_\xi\left[\frac{\partial \ell (\theta, \xi)}{\partial \theta_i}\right]$ exist throughout $\mathbb{R}^d$. Moreover, for any $\theta_1, \theta_2 \in B(\theta, r_\theta)$, Jensen's inequality and \cref{A:Lipschitz} give
\begin{equation}
    \left\| \mathbb{E}_\xi[\nabla_\theta \ell(\theta_1, \xi)] - \mathbb{E}_\xi[\nabla_\theta \ell(\theta_2, \xi)] \right\|
    \le \mathbb{E}_\xi \left[ \|\nabla_\theta \ell(\theta_1, \xi) - \nabla_\theta \ell(\theta_2, \xi)\| \right]
    \le L_\theta \|\theta_1 - \theta_2\|.
\end{equation}
In particular, all partial derivatives of $\mathbb{L}$ are continuous on $B(\theta, r_\theta)$, so $\mathbb{L}$ is continuously differentiable at $\theta$ with $\nabla_\theta \mathbb{L}(\theta) = \mathbb{E}_\xi \left[ \nabla_\theta \ell(\theta, \xi) \right]$, and $\nabla_\theta \mathbb{L}(\theta)$ is locally Lipschitz continuous.
\end{proof}
\subsection{Experimental details}
\label{sec:appendix_experiments}

\subsubsection{Experiment 1 (CIFAR-10)}
\label{sec:appendix_exp1}

\paragraph{Architecture.}
The network has three convolutional blocks with $32$, $64$ and $64$ channels, followed by a linear layer $1024 \to 10$. Each block applies a $3 \times 3$ convolution (stride $1$, zero padding $1$, with bias), GeLU in its exact (error-function) form, and $2 \times 2$ average pooling. The blocks and the output layer have $896$, $18{,}496$, $36{,}928$ and $10{,}250$ parameters, for a total of $66{,}570$.

\paragraph{Hyperparameters and evaluation.}
\Cref{tab:exp1_hyper} lists the settings. Both optimizers use the same values, the same initial weights and the same sequence of mini-batches.

\begin{table}[H]
\centering
\caption{Settings of Experiment~1.}
\label{tab:exp1_hyper}
\small
\begin{tabular}{@{}p{0.22\textwidth}p{0.72\textwidth}@{}}
\toprule
Setting & Value \\
\midrule
Data & CIFAR-10 training set ($50{,}000$ images); no augmentation \\
Preprocessing & Per-channel normalization of pixel values in $[0,1]$: \newline mean $(0.4914, 0.4822, 0.4465)$, standard deviation $(0.2470, 0.2435, 0.2616)$ \\
Initialization & PyTorch default initialization of all weights and biases, multiplied by $0.1$ \\
Step size & Constant, $\eta = 0.01$; no momentum or weight decay \\
Noise parameters & $\rho_1 = 10^{-7}$, $\rho_2 = 10^{-6}$, selected in pilot runs on a max-pooling variant of the network ($\rho_1/\rho_2 = 0.1$ escaped within $4{,}000$ iterations, $\rho_1/\rho_2 = 0.01$ did not) \\
Batch size & $128$; data reshuffled every epoch, last partial batch dropped ($390$ iterations per epoch) \\
Training length & $50$ epochs ($19{,}500$ iterations) \\
Seeds & $s \in \{0, 1, 2\}$: PyTorch seed $s$ for the initial weights; NumPy seed $s$ for the batch order; seed $s+1$ for the signs of $\Upsilon_n$ \\
Evaluation & Full training loss and $\norm{\lossgexp(\theta_n)}^2$ over all $50{,}000$ images every $100$ iterations; escape is the first evaluation with loss below $\ln 10 - 0.1$ \\
Loss landscapes & Seed $0$; $\lossexp{\theta^* + \alpha d_1 + \beta d_2}$ on a $31 \times 31$ grid, $\alpha, \beta \in [-1, 1]$; Gaussian directions (seed $1000$), filter-normalized to each run's weights, with zero bias entries; $5{,}000$ fixed training images; display clipped at $10$ \\

\bottomrule
\end{tabular}
\end{table}

\subsubsection{Experiment 2 (synthetic degenerate saddle)}
\label{sec:appendix_exp2}

\paragraph{Data and simulation.}
The dataset has $4{,}096$ inputs drawn uniformly from $\{-1, +1\}$. Since every sample has the same gradient,
\[
\nabla \mathbb{L}_q(a,b) = \left(0.4\, q\, a^3 (a^4 - 1)^{q-1},\; 0.2\, b\right),
\]
the $200$ trajectories of each configuration are simulated jointly in NumPy (double precision) with this analytic gradient. Trajectories start at the saddle $(0, 0)$ or at the nearby point $(0.01, 0.01)$. The constant step is $\eta = 0.01$, and the Robbins--Monro schedule is $\alpha_n = \eta\, n_0/(n_0 + n)$ with $n_0 = 1{,}000$. The isotropic control replaces $\Upsilon_n$ by $\xi_n \sim \mathcal{N}(0, \sigma^2 I)$ with $\sigma = \rho_1/\rho_2$.

\paragraph{Constants.}
All constants were computed before any trajectory was simulated.
\begin{itemize}
    \item The linearization radius $r_{\mathrm{lin}}$ is the largest $\abs{a}$ at which the gradient remainder $R_p$ along $e_a$ is at most half the leading term $\frac{\abs{\mudeg}}{(p-1)!}\abs{a}^3$; the escape radius is $r = r_{\mathrm{lin}}/2$.
    \item All mixed fourth-order derivatives at $\degsad$ vanish, so $L_p = 0$, and we take $C_0 = 0$. Then $K_p = \frac{\abs{\mudeg}}{(p-1)!} + K_p' r_{\mathrm{lin}}$, and $a$ in \Cref{theorem:lplrhandover_degenerate} is evaluated at $r_0 = r$. Both positivity conditions of \Cref{theorem:lplrhandover_degenerate} hold.
    \item $c' = 1/2$; $\rho_3$ is the maximum of $(\partial_a \mathbb{L}_q)^2$ over $\abs{a} \le r$; $\rho_2 = \rho_3$; and $\rho_1$ is chosen so that \cref{eq:degenerate_radius_bound} holds with equality at $r$.
    \item We use $\mu = 0.00871$ ($q = 2$) and $\mu = 0.240$ ($q = 4$). These lie below the largest values permitted by \Cref{theorem:lplrhandover_degenerate} and \Cref{corr:lklrhandover_degenerate} at radius $r$, which are $0.00994$ and $0.258$.
    \item The bound of \Cref{theorem:degenerate_poly_escape} uses $N = 0$, $c = 2$ and $K = \left(r + \eta(\sqrt{\rho_3} + \rho_1/\rho_2)\right)^2 - r^2$, the largest amount by which $Z_n^2$ can exceed $r^2$ in one step.
\end{itemize}
\Cref{tab:exp2_constants} lists the resulting values.

\begin{table}[H]
\centering
\caption{Constants of Experiment~2.}
\label{tab:exp2_constants}
\small
\begin{tabular}{@{}lcc@{}}
\toprule
Quantity & $q = 2$ & $q = 4$ \\
\midrule
$r_{\mathrm{lin}}$; $r$ & $0.841$; $0.420$ & $0.674$; $0.337$ \\
$K_p'$; $K_p$; $K_{p+1}$ & $0.476$; $1.200$; $0.060$ & $1.187$; $2.400$; $0.160$ \\
$a$ & $0.360$ & $1.440$ \\
$\rho_1$; $\rho_2 = \rho_3$ & $0.0257$; $0.00332$ & $0.0244$; $0.00347$ \\
$\eta \left(\rho_1/(\rho_2 + \rho_3)\right)^2$ & $0.150$ & $0.124$ \\
$\mu$ & $0.00871$ & $0.240$ \\
Overshoot $K$ & $0.0717$ & $0.0529$ \\
Isotropic control $\sigma$ & $7.75$ & $7.04$ \\
\bottomrule
\end{tabular}
\end{table}

\paragraph{Certified regions.}
Let $A = (a^4 - 1)^q$ and $B = b^2$. For $q = 2$, $R_{\mathrm{PL}} = (3.2\, a^6 A + 0.2\, B)/(A + B)$ is a weighted average of $3.2\, a^6$ and $0.2$, so $R_{\mathrm{PL}} \ge \psi = \min\{3.2\, a^6, 0.2\}$. For $q = 4$, $R_{\mathrm{KL}}^2 = (2.56\, a^6 A^{3/2} + 0.04\, B)/\left(0.1^{3/2}(A + B)^{3/2}\right)$, and the inequalities $(A + B)^{3/2} \le \sqrt{2}\,(A^{3/2} + B^{3/2})$ and $0.04\, B \ge (0.04/\abs{b})\, B^{3/2}$ give
\[
R_{\mathrm{KL}} \ge \psi = \left(\frac{\min\{2.56\, a^6,\ 0.04/\abs{b}\}}{0.1^{3/2}\sqrt{2}}\right)^{1/2}.
\]
Setting $\psi = \mu$ gives the boundaries of $\mathcal{D}_{\mathrm{PL}}$ and $\mathcal{D}_{\mathrm{KL}}$. On a dense grid inside each region, the exact ratio is never below $\mu$.

\paragraph{Protocol.}
Each configuration uses its own random number generator, with seed $100q$ (start at the saddle) or $100q + 1$ (start near the saddle). A trajectory is counted as diverged if a coordinate becomes non-finite, $\abs{a} > 10$ or $\abs{b} > 10^3$; no trajectory diverged. The escape time is $\tau = \inf\{n : \abs{a_n} \ge r\}$, the handover time $\tau_h$ is the first $n$ with $\theta_n \in \mathcal{D}$, and an exit from $\mathcal{D}$ is a step from inside to outside $\mathcal{D}$ after $\tau_h$. The loss plateau under a constant step is the median, across trajectories, of each trajectory's mean loss over the last $10{,}000$ iterations. 

\bibliographystyle{plain}
\bibliography{references}
\end{document}